\documentclass[10pt,twocolumn,letterpaper]{article}

\usepackage[pagenumbers]{cvpr}

\definecolor{cvprblue}{rgb}{0.21,0.49,0.74}
\usepackage[pagebackref,breaklinks,colorlinks,allcolors=cvprblue]{hyperref}
\usepackage{booktabs,tabularx}

\def\confName{CVPR}
\def\confYear{2027}

\title{LocoMan: A Large-Scale Dataset and Benchmark for Whole-Body Humanoid Loco-Manipulation}

\author{%
  Tengjie Zhu$^{1,*}$ \quad Guanzhu Ren$^{1,*}$ \quad Tianshuo Yang$^{2,*}$ \quad
  Fulong Liu$^{1,*}$ \quad Yuyao Zhu$^{1,*}$ \\
  Jiancong Ma$^{3}$ \quad Jiacheng Yang$^{4}$ \quad Guanyu Cai$^{1}$ \quad
  Quanbao Lin$^{1}$ \quad Zhongshan Liu$^{5}$ \\
  Ru Ying$^{5}$ \quad Ping Luo$^{2}$ \quad Xiaokang Yang$^{1}$ \quad
  Liang Xu$^{6,\dagger}$ \quad Yichao Yan$^{1,\ddagger}$ \quad Yao Mu$^{1,\ddagger}$ \\[4pt]
  {\normalsize $^{1}$Shanghai Jiao Tong University \quad $^{2}$University of Hong Kong \quad
   $^{3}$United Arab Emirates University} \\
  {\normalsize $^{4}$Zhejiang University \quad $^{5}$Baidu \quad $^{6}$Beijing Zhongguancun Academy} \\[5pt]
  {\normalsize \textbf{Project Page:}~\url{https://zhutengjie.github.io/LocoMan_page/}}%
}

\usepackage{booktabs}
\usepackage{multirow}
\usepackage{graphicx}
\usepackage{amssymb}
\usepackage{cuted}
\usepackage{caption}
\usepackage{float}
\usepackage{subcaption}
\usepackage{booktabs,multirow,threeparttable}
\usepackage{longtable,array,ragged2e}
\usepackage{needspace}

\newcommand{\benchname}{LocoMan\xspace}

\begin{document}
\maketitle

\begin{strip}
    \centering
    \vspace{-40pt}
    \includegraphics[width=\linewidth]{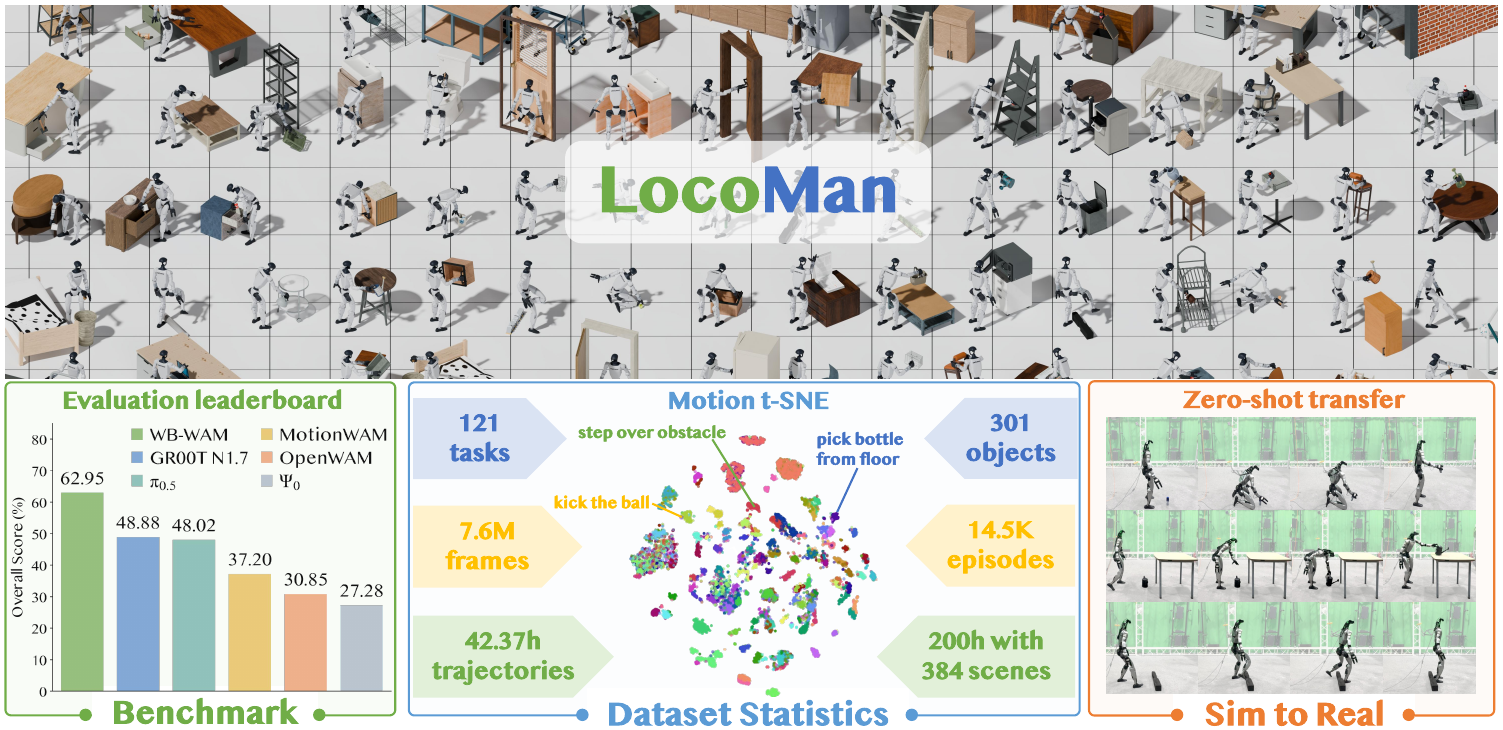}
    \captionsetup{hypcap=false}
    \captionof{figure}{
        \textbf{Overview of \benchname.} Our benchmark comprises 121 tasks, 14,510 demonstrations, and 301 objects. \textbf{Top:} Representative whole-body loco-manipulation tasks. \textbf{Bottom (left to right):} Policy evaluation, dataset statistics, and sim-to-real transfer.
    }
    \label{fig:teaser}
\end{strip}

\begingroup
  \renewcommand{\thefootnote}{\fnsymbol{footnote}}
  \footnotetext[1]{These authors contributed equally.}
  \footnotetext[2]{Project leader.}
  \footnotetext[3]{Co-corresponding authors.}
\endgroup

\begin{abstract}
% Humanoid robots possess highly articulated bodies that enable coordinated movements across the legs, torso, and arms, offering substantial potential for complex loco-manipulation tasks. However, existing datasets and benchmarks remain limited in their representation of challenging whole-body behaviors, particularly those involving substantial postural changes and coordinated lower-body movements. In this paper, we introduce a large-scale dataset and benchmark for humanoid whole-body loco-manipulation. Our dataset is collected through whole-body motion tracking in simulation and includes a broad range of tasks involving lower-body engagement, significant center-of-mass shifts, and coordinated whole-body movements. To improve visual diversity and support real-world deployment, we further incorporate extensive visual augmentation, including hybrid rendering with 3D Gaussian Splatting and domain randomization. We evaluate representative humanoid policies on the proposed benchmark and demonstrate zero-shot transfer to physical humanoid robots. Our work provides a resource for developing and evaluating humanoid loco-manipulation policies across challenging whole-body behaviors.

Whole-body humanoid loco-manipulation is crucial and challenging for general-purpose embodied intelligence, requiring the integration of locomotion, dexterous manipulation, and adaptive posture control. However, existing datasets and benchmarks offer limited coverage of these coordinated behaviors or narrow task suites, hindering systematic assessment of humanoid capabilities. We introduce \textbf{LocoMan}, a large-scale dataset and benchmark comprising 121 tasks across six capability categories, emphasizing active lower-body engagement, coordinated manipulation, and long-horizon execution. With immersive whole-body teleoperation, we collect 14,510 human demonstration trajectories involving 301 objects and totaling 42.37 hours of motion. LocoMan is further enriched with diverse visual observations through hybrid rendering across 384 3D Gaussian Splatting scenes and domain randomization. We systematically design and benchmark four downstream evaluation tasks: humanoid policy capability assessment, high- and low-level policy integration, sim-to-real transfer, and unseen-task generalization. Extensive evaluation on representative policies reveals persistent challenges for whole-body coordination, long-horizon execution, and policy-controller compatibility. Real-world evaluation on established corresponding simulated and physical tasks demonstrates zero-shot sim-to-real transfer. The evaluated policies also achieve modest success on unseen tasks involving novel objects and goal combinations. Our benchmark and dataset provide a unified resource for learning whole-body skills and systematically assessing humanoid capabilities and generalization.

\end{abstract}    
\section{Introduction}
\label{sec:intro}

% Humanoid loco-manipulation是什么，需要哪些能力；我们需要benchmarking这个任务
Loco-manipulation is fundamental for humanoid robots to accomplish physically demanding tasks that require coordinated locomotion, dexterous manipulation, and whole-body postural adaptation, \eg, traversing obstacles to retrieve objects from the ground. Recent advances in humanoid control~\cite{luo2026sonic,zeng2026scaling} and robotic foundation models~\cite{wei2026psi0,zheng2026motionwam,wang2026openwam,qin2026wbwam, zeng2026enfold} have greatly propelled progress toward general-purpose humanoid loco-manipulation, yet further advances call for a systematic and comprehensive benchmark.

Evaluating whole-body humanoid loco-manipulation remains limited in both real-world and simulation-based settings. Real-world evaluation offers direct assessment, but its high cost, substantial time requirements, and limited reproducibility hinder its use at scale. 
SIMPLE~\cite{wei2026simple} and HumanoidArena~\cite{wang2026humanoidarena} evaluate humanoid loco-manipulation policies in simulation. OASIS~\cite{yu2026oasis} uses whole-body teleoperation in simulation to collect demonstrations for policy learning and evaluates the trained policies on a physical humanoid.
Table~\ref{tab:benchmark_comparison} summarizes data collection, task coverage, and evaluation across these studies. SIMPLE uses upper-body targets and base locomotion commands. OASIS reports experiments on four tasks, and the HumanoidArena benchmark comprises seven.
% Moreover, the ability of humanoid robots to perform complex, long-horizon manipulation in a human-like manner through coordinated postural adaptation and balance control remains insufficiently assessed.
Moreover, humanoid capabilities for complex, long-horizon, human-like manipulation through coordinated postural adaptation and balance control remain insufficiently assessed.
% TODO 是否有更多的设计

% 交代benchmark的设计，包含哪些特点。1. 全身；2. 灵巧操作；3. 多样肢体协调动作；4. 长程任务
% 交代dataset的构建
% We introduce \benchname, a simulation benchmark and demonstration dataset for systematically evaluating humanoid loco-manipulation across tasks with diverse whole-body coordination requirements. The task suite focuses on manipulation that requires active lower-body participation, substantial postural changes, and coordinated movements of the legs, torso, and arms. To collect demonstrations, we develop a PICO-based virtual reality (VR) teleoperation pipeline that maps human whole-body movements to a simulated humanoid in real time. Using this pipeline, we collect 14,510 demonstration trajectories spanning 121 tasks and 301 distinct objects, totaling 42.37 hours of recorded motion and over 7.6 million image frames before augmentation. To increase visual diversity, we augment these observations with hybrid rendering using 384 3D Gaussian Splatting (3DGS) scenes, along with randomization of object materials, lighting, camera parameters, and image appearance. These augmentations yield approximately 200 hours of visual sequences, providing diverse perceptual conditions for studying policy learning and robustness.

We introduce \benchname, a simulation benchmark and dataset for systematically evaluating humanoid loco-manipulation across tasks with diverse whole-body coordination demands. The task suite emphasizes active lower-body participation, substantial postural changes, and coordinated leg, torso, and arm movements. We develop a PICO-based virtual reality (VR) teleoperation pipeline that maps human whole-body motion to a simulated humanoid in real time. Using this pipeline, we collect 14,510 demonstration trajectories across 121 tasks and 301 distinct objects, comprising 42.37 hours of motion and over 7.6 million image frames before augmentation. To expand visual diversity, we combine hybrid rendering using 384 3D Gaussian Splatting (3DGS) scenes with randomization of object materials, lighting, camera parameters, and image appearance. This yields approximately 200 hours of visual sequences for studying policy learning and robustness.

% 1. 完整评测；2. 大小脑结合；3. sim-to-real；4. unseen task泛化
Building on this benchmark, we conduct four comprehensive downstream experimental studies to characterize the capability boundaries, control dependencies, and transferability of humanoid loco-manipulation systems.
\textbf{1) Comprehensive policy evaluation.} We benchmark six representative vision-language-action (VLA) and world action model (WAM) policies across six task categories under a unified evaluation protocol. The reported results reveal substantial performance differences across capabilities, with postural adaptation, whole-body coordination, and long-horizon execution remaining major challenges.
\textbf{2) High- and low-level policy integration.} We study hierarchical architectures that combine high-level action generation with SONIC~\cite{luo2026sonic} and ScaleBFM~\cite{zeng2026scaling} as low-level whole-body controllers. Our analysis identifies controller-specific tracking biases as a source of task failure and a barrier to demonstration reuse, highlighting the importance of aligning high-level action supervision with low-level execution.
\textbf{3) Sim-to-real transfer.} We evaluate policies on the physical humanoid to assess the transferability of simulation-trained behaviors and examine how reliably simulation-based evaluations reflect real-world performance.
% TODO: Add the observed sim-to-real conclusion once the experimental findings are provided.
\textbf{4) Unseen-task generalization.} We evaluate policies on previously unseen tasks to investigate whether multi-task demonstrations support the transfer of learned whole-body skills beyond the training tasks.
Our main contributions are:
\begin{itemize}
    \item We introduce \benchname, a simulation benchmark for humanoid loco-manipulation spanning 121 tasks and six capability categories under a unified, reproducible evaluation protocol.
    \item We construct a dataset of 14,510 whole-body teleoperation demonstrations involving 301 objects, with hybrid rendering and augmentation providing approximately 200 hours of visual sequences.
    \item We evaluate representative policies, high/low-level policy integration, sim-to-real transfer, and unseen-task generalization, revealing bottlenecks in whole-body execution.
\end{itemize}

\begin{table}[t]
\centering
\caption{Teleoperation schemes, dataset scale, unseen-task evaluation, and real-world deployment in humanoid loco-manipulation studies. Hours and trajectory counts refer to unaugmented demonstrations. $\times$ denotes capabilities not explicitly reported.}
\vspace{-5pt}
\label{tab:benchmark_comparison}

\setlength{\tabcolsep}{4pt}
\renewcommand{\arraystretch}{1.15}

\resizebox{\columnwidth}{!}{
\begin{tabular}{lcccccc}
\toprule
&
Teleop. &
Tasks &
Hours &
Traj. &
Unseen Task &
Real Deploy. \\
\midrule
SIMPLE~\cite{wei2026simple}
& Decoupled & 60 & 20.40 & 6,000 & $\times$ & $\checkmark$ \\

OASIS~\cite{yu2026oasis}
& Whole-body & 4 & N/R & 200 & $\times$ & $\checkmark$ \\

HumanoidArena~\cite{wang2026humanoidarena}
& Whole-body & 7 & 7.71 & 1,400 & $\times$ & $\times$ \\

\midrule
\textbf{Ours}
& \textbf{Whole-body}
& \textbf{121}
& \textbf{42.37}
& \textbf{14,510}
& $\checkmark$
& $\checkmark$ \\
\bottomrule
\end{tabular}
}
\vspace{-10pt}
\end{table}

\begin{figure*}[t]
    \centering
    \includegraphics[width=0.95\textwidth]{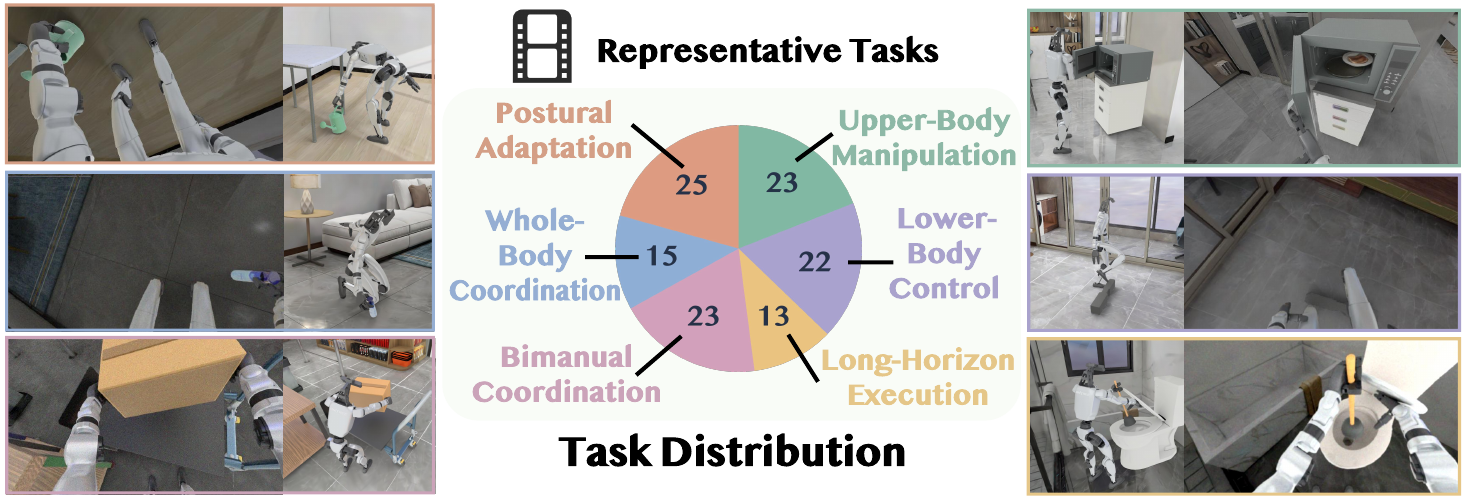}
    \caption{
        \textbf{Overview of the \benchname task suite.} The benchmark comprises 121 tasks assessing locomotion and manipulation, postural adaptation, whole-body coordination, and long-horizon execution. The central chart summarizes the task distribution, while the surrounding panels show egocentric and third-person views of representative tasks.
    }
    \label{fig:task}

\end{figure*}

\section{Related Work}
\label{sec:formatting}

\noindent \textbf{Whole-Body Loco-Manipulation.}
Early research on humanoid whole-body control primarily relied on model-based planning and optimization~\cite{herzog2016momentum,kuindersma2016optimization,ferrari2017humanoid}.
With advances in GPU-accelerated simulation~\cite{makoviychuk2021isaacgym,nvidia2026isaacsim,zakka2026mjlab}, reinforcement learning has enabled increasingly capable whole-body control policies~\cite{fu2023deep,dao2024simtoreal,liao2026beyondmimic}.
Recent works further incorporate egocentric visual perception for loco-manipulation~\cite{luo2025pdc,he2026viral}, although many remain task-specific.
Meanwhile, advances in vision-language-action and world-action models~\cite{kim2024openvla,black2025pi05,nvidia2025gr00tn16,jiang2025wholebodyvla,wei2026psi0,ma2026dit4dit}, agentic planning~\cite{li2026roboclaw}, and general-purpose whole-body controllers~\cite{he2025hover,luo2026sonic,zeng2026scaling} have supported hierarchical frameworks combining high-level visual policies with low-level motion control~\cite{zheng2026motionwam,qin2026wbwam}.
Further progress in these systems relies on large-scale, high-quality demonstration data covering diverse whole-body interactions.
To support this need, we introduce a humanoid loco-manipulation dataset and benchmark representative high-level policies with different low-level controllers.

\noindent \textbf{Datasets and Benchmarks.}
Datasets for humanoid loco-manipulation primarily draw on real-world robot demonstrations, egocentric human recordings, and simulation.
Real-world whole-body datasets~\cite{zhao2025humanoideveryday,unitree2026unifolmWBT} provide high-fidelity demonstrations but incur substantial collection costs.
Egocentric human data~\cite{kareer2024egomimic,yang2025egovla,egodex,shi2026egohumanoid} offer a scalable alternative, although the eigen-matter gap remains a challenge.
Simulation-based approaches~\cite{yu2026oasis,wei2026simple} support scalable and cost-effective data collection.
Within simulation, automatic data generation and augmentation~\cite{lin2026humanoidmimicgen,grail2026,zhang2026intermimicgen} enable efficient data expansion, while direct teleoperation provides a flexible means of collecting diverse, coordinated whole-body behaviors.

Recent simulation-based efforts have developed datasets and benchmarks for humanoid loco-manipulation.
SIMPLE~\cite{wei2026simple} combines automated motion planning and VR teleoperation, primarily using upper-body motion targets and base locomotion commands.
OASIS~\cite{yu2026oasis} and HumanoidArena~\cite{wang2026humanoidarena} incorporate explicit lower-body participation in interaction tasks, but cover relatively limited task sets.
Nevertheless, large-scale datasets with broad coverage of physically demanding whole-body interactions remain scarce.
We therefore curate a large-scale humanoid loco-manipulation dataset emphasizing diverse behaviors involving substantial postural changes, center-of-mass shifts, and coordinated movements of the legs, torso, and arms.
Building on this dataset, we establish a benchmark with representative tasks to support policy learning and evaluation.

\section{The \benchname Benchmark}

% TODO 先总写一段，介绍benchmark的基本情况。
\benchname serves as a simulation-based benchmark for evaluating whole-body humanoid loco-manipulation, comprising 121 meticulously designed tasks that emphasize lower-body engagement, substantial postural changes, coordinated leg, torso, and arm movements, and long-horizon execution. We simulate the modified Unitree G1 humanoid in MuJoCo and generate visual observations using Isaac Sim with 3D Gaussian Splatting (3DGS)-based hybrid rendering. Policies are evaluated under shared, pre-generated randomized configurations. Performance is scored automatically using task-specific completion criteria, with partial completion credited for long-horizon tasks.

% \subsection{Randomized Evaluation Setup}

% We establish a randomized evaluation protocol to assess policy robustness under diverse environmental conditions. We use MuJoCo for physics simulation and Isaac Sim with real-time 3DGS-based hybrid rendering for visual observations. Evaluation conditions are randomized across scenes, lighting, and robot-object spatial configurations. To ensure fair and reproducible comparisons, all evaluation configurations are
% pre-generated and fixed across methods.

% TODO 这一段介绍一共设计了多少动作，物体类别等，重点是，为什么要设计这些动作
\subsection{Task Suite Design}

\begin{figure*}[t]
    \centering
    \includegraphics[width=\textwidth]{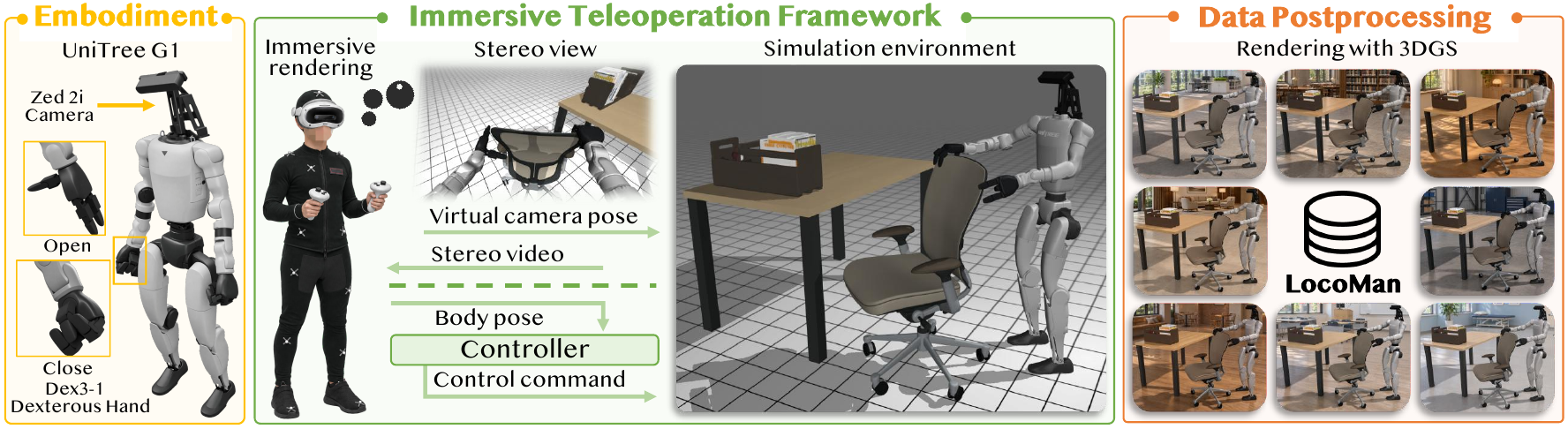}
    \caption{
        \textbf{Overview of the LocoMan data collection framework.}  
        Optical motion capture and immersive VR feedback enable whole-body teleoperation of Unitree G1 in MuJoCo. Collected trajectories are rendered with diverse 3DGS backgrounds to enrich visual diversity.
    }
    \label{fig:framework}
    \vspace{-10pt}
\end{figure*}

\benchname comprises 121 tasks involving 301 distinct objects, spanning diverse demands on balance, contact interaction, coordination, and sequential execution. As shown in Figure~\ref{fig:task}, the tasks are organized into six categories based on their primary execution requirement:
\textbf{\textit{1) Lower-Body Control}} (22 tasks) assesses body control through lower-limb actions for task completion, including kicking balls, stepping over obstacles, and pressing pedals;
\textbf{\textit{2) Upper-Body Manipulation}} (23 tasks) evaluates manipulation under varied object motion constraints through grasping small objects and operating articulated objects such as doors, drawers, and lids;
\textbf{\textit{3) Postural Adaptation}} (25 tasks) assesses balance during substantial postural changes, including bending and squatting to move objects at different heights or operate hinged objects at low heights;
\textbf{\textit{4) Whole-Body Coordination}} (15 tasks) evaluates coordination between upper and lower limbs through placing objects in pedal-operated bins and kneeling to retrieve objects from the floor;
\textbf{\textit{5) Bimanual Coordination}} (23 tasks) assesses dual-arm coordination through carrying large objects with both hands and simultaneous bimanual manipulation; and
\textbf{\textit{6) Long-Horizon Execution}} (13 tasks) evaluates sequential completion of all required subgoals in tasks such as placing a drink in a refrigerator and unclogging a toilet with a plunger.
Appendix~\ref{sec:complete_task_specifications} lists the tasks by category and describes each one.

% TODO 这里介绍benchmark能够支持四种下游实验，
% 第一种：全身loco-manip的策略评估；除了第一种任务；
% 第二种：要讲清楚为什么你的benchmark可以做这个任务，以及为什么要做这个high and low-level policy integration的问题，这个问题重要性在哪；
% 第三种，要介绍一下你的高斯的处理，从而能够赋能sim-to-real，以及to-real怎么设计的
% 第四种，介绍unseen的任务设计
% 这四种任务看看能不能formulate一下，公式化表达

\subsection{Downstream Tasks}
\benchname is built with four central questions about the capability boundaries, control dependencies, and transferability of humanoid loco-manipulation policies. These questions guide the benchmark's task coverage, data collection, and evaluation settings, connecting the assessment of whole-body skills to their execution and deployment.

% \par\vspace{.5em}
\noindent\textbf{\textit{Q1: What are the capability boundaries of current humanoid policies?}}
Understanding the capability boundaries of humanoid policies requires examining how performance varies with the demands of balance, postural adaptation, coordinated interaction, and sequential execution. \benchname organizes diverse tasks by their primary capability requirements, providing a structured basis for assessing strengths and limitations across whole-body behaviors. This design supports identifying challenging skill combinations and investigating the bottlenecks of humanoid loco-manipulation.

% \par\vspace{.5em}
% \noindent\textbf{High- and low-level policy integration. } Whole-body loco-manipulation requires appropriate high-level
% planning and reliable low-level execution to maintain balance
% and coordinate contacts.
% Tracking deviations can disrupt intended contacts or cause
% balance loss, preventing task completion even when the
% high-level plan is appropriate.
% This motivates studying the compatibility between high-level
% planning and low-level execution and its impact on task completion.
% \benchname provides diverse whole-body interaction tasks and
% accurately recorded robot--object interaction trajectories,
% enabling the construction of supervision targets tailored to
% different control interfaces.

% \par\vspace{.5em}
\noindent \textbf{\textit{Q2: How does low-level execution shape high-level policy performance?}}
Whole-body task completion depends on translating high-level motion plans into balanced movements and precise contacts. Tracking deviations can alter intended interactions and compromise an otherwise appropriate plan. \benchname records both human commands and robot-object interaction trajectories, supporting supervision tailored to different control interfaces. By pairing high-level policies with different whole-body controllers, we investigate how policy-controller compatibility and tracking behavior influence task completion and the reuse of demonstrations across control configurations.

% \par\vspace{.5em}
% \noindent\textbf{Sim-to-real transfer.}
% To facilitate zero-shot policy transfer to the physical robot,
% we combine object-level alignment with extensive visual augmentation.
% First, we reconstruct six real-world objects in simulation
% using Rodin~\cite{hyper3drodin} and manually refine their physical
% parameters to better match real-world interaction behavior.
% Second, motivated by the use of reconstructed scenes and visual
% domain randomization in VLK~\cite{wang2026vlk}, we employ hybrid
% rendering of simulated robots and objects across 384 3DGS scenes.
% This visual diversity is intended to encourage policies to focus
% on task-relevant cues and reduce reliance on specific backgrounds.
% We further randomize lighting, object materials, and camera
% parameters, and apply image-level augmentations to improve
% robustness to visual variations.

% \par\vspace{.5em}
\noindent\textbf{\textit{Q3: To what extent do simulation-trained skills transfer to the real world?}}
We construct corresponding simulated and physical tasks to study zero-shot transfer and examine how simulation performance relates to real-world execution. To support this evaluation, we reconstruct six real-world objects using Rodin~\cite{hyper3drodin} and refine their physical parameters to better match real-world interactions. Motivated by reconstructed scenes and visual domain randomization in VLK~\cite{wang2026vlk}, we combine hybrid rendering across 384 3DGS scenes with randomization of lighting, object materials, and camera parameters, as well as image-level augmentation. This design broadens visual coverage while preserving the task-relevant interactions needed for comparison across domains.

% \par\vspace{.5em}
% \noindent\textbf{Unseen-task generalization.}
% Generalization across diverse tasks is a central goal of
% humanoid loco-manipulation.
% To investigate whether policies trained on our dataset can
% transfer learned skills to unseen tasks, we construct eight
% new evaluation tasks across two generalization settings,
% with four tasks per setting.
% \textit{Object generalization.}
% We introduce objects absent from the training demonstrations
% or reuse objects from other training tasks to create unseen
% object--goal combinations.
% For example, in a task involving object transfer between shelves,
% we replace the beverage bottle with a toy block absent from
% the training data.
% \textit{Compositional generalization.}
% We construct new tasks through novel combinations of existing
% task goals, assessing whether policies can compose learned
% whole-body skills to generate new execution trajectories.
% For example, we replace the destination table with a shelf
% in a box transport task, requiring the policy to recombine
% the learned skills of carrying a box and placing it on a shelf.

% \par\vspace{.5em}
\noindent\textbf{\textit{Q4: Can learned whole-body skills generalize to unseen tasks?}}
We construct eight tasks absent from the training dataset, with four tasks in each of two generalization settings. \textit{Object Generalization} introduces unseen objects or new object-goal combinations using objects from other training tasks; for example, replacing a beverage bottle with an unseen toy block in a shelf-transfer task. \textit{Compositional Generalization} combines familiar task goals into new execution sequences; for example, changing the destination in a box-transport task from a table to a shelf, requiring the combination of box carrying and shelf placement. Together, these settings assess whether multi-task demonstrations support the reuse and composition of whole-body skills beyond the tasks observed during training.

\label{Downstream}

\section{The \benchname Dataset}

% To support learning the diverse whole-body skills required by \benchname, we further construct a large-scale demonstration dataset. Through immersive whole-body teleoperation in simulation, we collect 14,510 trajectories spanning 121 tasks and 301 distinct objects, comprising 42.37 hours of motion at 400~Hz. Visual observations are rendered from these trajectories at 50~Hz, yielding more than 7.6 million image frames. To broaden visual coverage, we combine hybrid rendering across 384 3DGS scenes with extensive visual augmentation, yielding approximately 200 hours of visual sequences.

We construct a large-scale demonstration dataset for learning diverse whole-body skills in \benchname. Through immersive whole-body teleoperation in simulation, we collect 14,510 trajectories spanning 121 tasks and 301 objects, totaling 42.37 hours of motion recorded at 400~Hz. Rendering visual observations at 50~Hz produces over 7.6 million image frames. Hybrid rendering across 384 3DGS scenes and extensive visual augmentation expand visual diversity, yielding approximately 200 hours of visual sequences.

\subsection{Dataset Collection}

% \par\vspace{.5em}
\noindent \textbf{Robot Embodiment.}
% \subsubsection{Robot Embodiment and Simulation Environment}
We adopt a modified 29-DoF Unitree G1 humanoid robot equipped with two 7-DoF three-fingered hands, replacing its original head-mounted camera with a ZED 2i camera, as shown in Figure~\ref{fig:framework}. We construct a corresponding simulation model that replicates the modified physical platform, with calibrated camera intrinsics and extrinsics to ensure sim-to-real consistency. Since our primary focus is on whole-body motion, we simplify hand control using a fixed closed-chain mechanism.

% \subsubsection{Simulation Environment}
% \par\vspace{.5em}
\noindent \textbf{Simulation Environment.}
We adopt MuJoCo for physics-based teleoperation data collection, running the simulation at 2000~Hz and recording simulation states at 400~Hz.
We curate simulation assets from publicly available 3D repositories~\cite{robocasa2024,kim2026molmospaces,polyhaven,synthesisassets}. Additionally, we use Rodin~\cite{hyper3drodin} to generate 3D models from real-world references, enabling corresponding tasks to be validated on the physical robot. 
To balance simulation efficiency and contact fidelity, we apply CoACD~\cite{wei2022coacd} to perform approximate convex decomposition on the collision meshes of all assets.

% \subsubsection{Immersive Teleoperation Framework}
% \par\vspace{.5em}
\noindent \textbf{Immersive Teleoperation Framework.}
We adopt SONIC~\cite{luo2026sonic} as our low-level whole-body controller and employ an optical motion capture system to accurately capture human motions. The reference motions are encoded into 64-D motion tokens using the SONIC motion encoder, which, together with robot proprioceptive observations, serve as inputs to the low-level controller. During teleoperation, we record the human reference motions, proprioceptive observations, and corresponding motion tokens at 50 Hz, with the latter serving as action targets for high-level VLA training. 
To enhance operators' spatial awareness, we develop an immersive VR rendering framework for PICO headsets.
Unlike conventional visual feedback based on egocentric camera streams~\cite{zhao2025xrobotoolkit}, our framework directly renders the simulated 3D environment with stereoscopic views synchronized to headset motion. This provides richer depth cues and spatial context, facilitating more intuitive teleoperation of complex whole-body tasks.

\subsection{Dataset Characteristics}

\noindent \textbf{Visual Augmentation.}
% To facilitate sim-to-real transfer and broaden the visual coverage of our dataset, we combine high-fidelity rendering with visual augmentation.
% Specifically, we replay the collected trajectories in Isaac Sim with randomly selected, task-compatible 3DGS scenes.
% Egocentric observations are rendered using the same camera intrinsics and extrinsics as the real robot.
% We select a total of 384 3DGS scenes from InteriorGS~\cite{miao2026towards,InteriorGS2025} and DL3DV-10K~\cite{ling2024dl3dv} for visual rendering.
% To further reduce the sim-to-real visual gap, we randomize lighting, camera parameters, and object materials, along with image-level augmentations.
To broaden visual coverage and facilitate sim-to-real transfer, we combine high-fidelity rendering with visual augmentation. We replay collected trajectories in Isaac Sim using randomly selected, task-compatible scenes from a pool of 384 3DGS scenes sourced from InteriorGS~\cite{miao2026towards,InteriorGS2025} and DL3DV-10K~\cite{ling2024dl3dv}. Egocentric rendering uses the real robot's camera intrinsics and extrinsics as the nominal configuration. We further randomize lighting, camera parameters, and object materials and apply image-level augmentations.

% \subsubsection{Cross-Tracker Adaptation Study}
% \label{sec:cross_tracker}
% In practice, motion trackers often exhibit systematic tracking biases for certain motions (e.g., insufficient foot lift), which can lead to task failures. Consequently, training high-level policies on human-issued commands often yields better performance than using executed robot trajectories, but makes transferring data across trackers challenging. 
% We therefore introduce an auxiliary RL policy that takes future trajectories in the robot's local frame and proprioceptive states as input, and predicts position offsets for five key bodies. These offsets are added to the recorded trajectories before being fed into the low-level tracker, enabling trajectory refinement without modifying its weights.

\noindent \textbf{Modalities.}
Our dataset provides the following: \textbf{1) Simulation states.} We record MuJoCo simulation states at 400~Hz, enabling replay of the entire scene to extract robot and object states and generate observations from a variety of virtual sensors. \textbf{2) Human commands.} During teleoperation, we record human reference motions and the corresponding 64-D SONIC tokens, and binary hand open/close commands. \textbf{3) Visual observations.} We provide augmented egocentric images from the left head camera ($672 \times 376$ pixels, 50~Hz). Virtual sensors can be reconfigured for re-rendering. \textbf{4) Annotations.} The dataset also includes annotations associated with the recorded demonstrations.

\noindent \textbf{Diversity.}
% Since our dataset focuses on humanoid whole-body task execution, we further evaluate \textbf{whole-body motion diversity}, in addition to reporting dataset scale and task and object coverage. We adopt the pairwise motion diversity metric used in HumanML3D~\cite{Guo_2022_CVPR} and extend it to
% evaluate motion variations at two levels:
% \textbf{inter-task diversity (ITD)}, computed between
% motions from different tasks, and
% \textbf{intra-task diversity (IAD)}, computed between
% motions within the same task.
% Additionally, we employ \textbf{motion entropy (ME)},
% following HUMOTO~\cite{Lu_2025_ICCV}, to quantify
% the distribution of motion patterns using normalized
% Shannon entropy over K-means clusters.
% For fair comparison, we use a unified motion representation,
% equal sampling budgets, and shared clustering centers
% across all datasets, with $K \in \{128, 256\}$.
To assess \textbf{whole-body motion diversity}, we apply the pairwise diversity metric used in HumanML3D~\cite{Guo_2022_CVPR} to compute \textbf{inter-task diversity (ITD)} between motions from different tasks and \textbf{intra-task diversity (IAD)} within the same task. Following HUMOTO~\cite{Lu_2025_ICCV}, we compute \textbf{motion entropy (ME)} as normalized Shannon entropy over K-means clusters. For fair comparison, we use a common motion representation, equal sampling budgets, and shared cluster centers across datasets, with $K \in \{128, 256\}$.

\begin{table}[t]
    \centering
    \caption{Comparison of whole-body motion diversity. Higher values indicate greater diversity. Best results are shown in bold.}
    \label{tab:motion_diversity}
    \setlength{\tabcolsep}{5pt}
    \resizebox{\columnwidth}{!}{
    \begin{tabular}{lcccc}
        \toprule
        \multirow{2}{*}{Dataset}
        & \multirow{2}{*}{ITD $\uparrow$}
        & \multirow{2}{*}{IAD $\uparrow$}
        & \multicolumn{2}{c}{ME $\uparrow$} \\
        \cmidrule(lr){4-5}
        & & & $K=128$ & $K=256$ \\
        \midrule
        \benchname (Ours)
        & \textbf{2.042} & 1.449
        & \textbf{0.792} & \textbf{0.802} \\
        GRAIL~\cite{grail2026}
        & 1.755 & \textbf{1.504}
        & 0.739 & 0.750 \\
        HumanoidArena~\cite{wang2026humanoidarena}
        & 1.577 & 1.349
        & 0.737 & 0.752 \\
        SIMPLE~\cite{wei2026simple}
        & 1.205 & 0.815
        & 0.603 & 0.616 \\
        \bottomrule
    \end{tabular}
    }
    \vspace{-5pt}
\end{table}
\section{Experiment}

% All policies are trained on 16 NVIDIA A100 GPUs for 48 hours. Each policy is initialized from its respective official pretrained checkpoint and fine-tuned on our dataset. We follow the training configurations and procedures recommended by each model's official implementation, retaining its original fine-tuning strategy, including full-parameter fine-tuning or backbone-frozen fine-tuning, without introducing additional modifications. Detailed model-specific training configurations and hyperparameters are provided in the Appendix.

\subsection{Experimental Setup}

\begin{table*}[t]
    \centering
    \small
    \setlength{\tabcolsep}{4pt}
    \renewcommand{\arraystretch}{1.15}
    \caption{Scores (\%) denote success rates for the first five categories and the mean fraction of completed subgoals for Long-Horizon Execution.
Overall is the average score across all 121 tasks.
Best results in each column are shown in bold. }
    \label{tab:policy_comparison}
    \begin{tabular*}{\textwidth}{@{\extracolsep{\fill}}lccccccc}
        \toprule
        \shortstack{Policy}
        & \shortstack{Lower-Body\\Control}
        & \shortstack{Postural\\Adaptation}
        & \shortstack{Whole-Body\\Coordination}
        & \shortstack{Upper-Body\\Manipulation}
        & \shortstack{Bimanual\\Coordination}
        & \shortstack{Long-Horizon\\Execution}
        & \shortstack{Overall} \\
        \midrule
        $\pi_{0.5}$~\cite{black2025pi05}
        & 75.45 & 39.20 & 40.00
        & 58.26 & 42.61 & 19.28 & 48.02 \\

        GR00T N1.7~\cite{nvidia2026gr00tn17}
        & \textbf{87.50} & 38.20 & 31.00
        & 53.26 & 42.61 &  28.03
        & 48.88 \\

        $\Psi_0$~\cite{wei2026psi0}
        & 80.23 & 11.00 & 22.33
        & 25.87 & 8.70 & 10.08 & 27.28 \\
        \midrule
        MotionWAM~\cite{zheng2026motionwam}
        & 71.36 & 24.80 & 34.67
        & 36.52 & 32.83 & 15.10 & 37.20 \\

        OpenWAM~\cite{wang2026openwam}
        & 79.09 & 11.80 & 24.67
        & 32.39 & 17.83 & 13.32 & 30.85 \\

        WB-WAM~\cite{qin2026wbwam}
        & 85.68 & \textbf{51.00} & \textbf{55.67} & \textbf{73.91} & \textbf{59.78} & \textbf{42.04} & \textbf{62.95} \\
        \bottomrule
    \end{tabular*}
    \vspace{-5pt}
\end{table*}

% \par\vspace{.5em}
\noindent\textbf{Baselines and Training.}
We evaluate six high-level policies from two model families:
vision-language-action (VLA) models, including
GR00T N1.7~\cite{nvidia2026gr00tn17},
$\pi_{0.5}$~\cite{black2025pi05}, and
$\Psi_0$~\cite{wei2026psi0};
and world action models (WAMs), including
MotionWAM~\cite{zheng2026motionwam},
OpenWAM~\cite{wang2026openwam}, and
WB-WAM~\cite{qin2026wbwam}.
In the main policy comparison, all six policies share the same
input and output interfaces.
Each policy is initialized from its official pretrained checkpoint
and fine-tuned on our dataset using 32 NVIDIA A100 GPUs for 48 hours.
We follow each model's official fine-tuning protocol,
with detailed configurations provided in Appendix~\ref{sec:training_details}.

% \par\vspace{.5em}
\noindent\textbf{Evaluation Protocol.}
Our simulation environment uses MuJoCo as the physics backend
and Isaac Sim for visual rendering, incorporating 3DGS-based
hybrid rendering to generate visual observations.
For each task in the main suite, we pre-generate 20 randomized
configurations that vary the scene, lighting, and relative
object placements.
% In the main policy comparison, SONIC is fixed as the low-level
% controller, and all six policies are evaluated on the same
% configurations.

% \par\vspace{.5em}
\noindent\textbf{Evaluation Metrics.}
Task completion is assessed automatically from simulated robot
and object states using task-specific criteria, including
geometric and contact conditions.
Each rollout receives a binary success score, except for
long-horizon tasks, which are scored by the fraction of completed
subgoals.
For each task in the main suite, we average rollout scores over
the 20 evaluation configurations.
Category-level and overall completion scores are then computed
by averaging task scores within each category and across all
121 tasks, respectively.

\begin{table}[t]
    \centering
    \small
    \setlength{\tabcolsep}{2pt}
    \renewcommand{\arraystretch}{1.1}
    \caption{Evaluation scores (\%) of GR00T N1.7 and WB-WAM
using ScaleBFM as the low-level controller.
Category order and metrics follow
Table~\ref{tab:policy_comparison}.}
    \label{tab:policy_integration}
    \begin{tabular*}{\columnwidth}
        {@{\extracolsep{\fill}}lccccccc@{}}
        \toprule
        Tracker & LBC & PA & WBC & UBM & BC & LHE & Overall \\
        \midrule
        WB-WAM~\cite{qin2026wbwam}
        & 52.73 & 9.60 & 26.67
        & 19.13 & 10.65 & 7.18
        & 21.31 \\
        GR00T N1.7~\cite{nvidia2026gr00tn17}
        & 40.23 & 14.00 & 12.67 & 19.35 & 7.17 & 4.87
        & 17.34 \\
        \bottomrule
    \end{tabular*}
    \vspace{-5pt}
\end{table}

\subsection{Comprehensive Policy Evaluation}

% We first evaluate existing high-level policies on all 121 tasks to assess their performance across different task demands. The baselines include vision-language-action (VLA) models and world action models (WAMs), all using SONIC as the fixed low-level controller.
% Table~\ref{tab:policy_comparison} summarizes their overall performance and scores across the six task categories.

We compare high-level policies with SONIC~\cite{luo2026sonic}
fixed as the low-level controller, examining overall task
completion and performance differences across capability categories.

% \par\vspace{.5em}
\noindent\textbf{Policy interface and supervision.}
All six high-level policies share the following input-output interface:
\begin{equation}
    \hat{\mathbf{Z}}_t =
    \pi_{\theta}
    \left(
        \mathbf{I}_t,
        \mathbf{l},
        \mathbf{s}_t
    \right),
    \qquad
    \hat{\mathbf{Z}}_t \in \mathbb{R}^{66 \times 40},
\end{equation}
where $\mathbf{I}_t$ is the left head camera image,
$\mathbf{l}$ is the language instruction, and
$\mathbf{s}_t \in \mathbb{R}^{46}$ is the robot's proprioceptive
state, comprising 29 body joint positions, 14 finger joint
positions, and a 3D projected gravity vector.
Each action chunk spans 40 timesteps, with a
64-dimensional SONIC motion token and two hand-closure
commands per timestep.
Training targets are motion tokens and binary
hand-closure commands recorded during teleoperation.
During execution, the low-level SONIC controller uses the
predicted motion tokens to control the robot's body at 50~Hz,
while the hand-closure commands directly control the fingers.

% \par\vspace{.5em}
\noindent\textbf{Quantitative results.}
As shown in Table~\ref{tab:policy_comparison}, WB-WAM achieves
the highest overall score of 62.95\% and leads in five of
the six task categories.
It outperforms the other WAM baselines by over 25 percentage
points in overall score.
Among the VLA baselines, GR00T N1.7 and $\pi_{0.5}$ achieve
similar overall scores, both around 48\%.
Across the evaluated policies, Whole-Body Coordination
and Long-Horizon Execution remain challenging.

\begin{figure*}[t]
    \centering
    \begin{subfigure}[t]{0.49\textwidth}
        \centering
        \includegraphics[width=\linewidth]{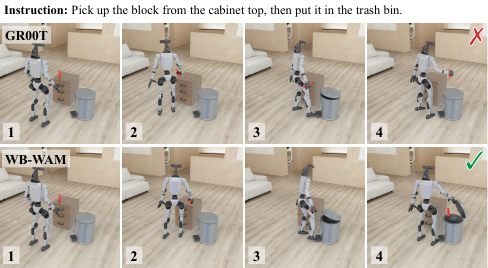}
        \caption{}
        \label{fig:task27}
    \end{subfigure}
    \hfill
    \begin{subfigure}[t]{0.49\textwidth}
        \centering
       \includegraphics[width=\linewidth]{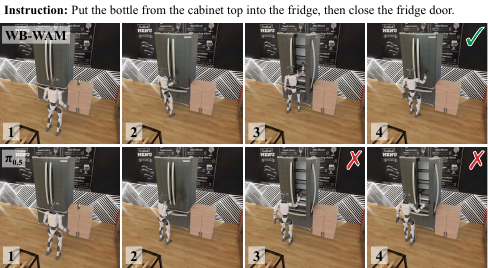}
        \caption{}
        \label{fig:task70}
    \end{subfigure}
    \vspace{-5pt}
    \caption{\textbf{Representative task executions.}
We compare WB-WAM with GR00T N1.7 on a whole-body coordination
task (a) and with $\pi_{0.5}$ on a long-horizon task (b).
Green check marks and red crosses indicate task success
and failure, respectively.}
    \label{fig:task27_task70}
\end{figure*}

% \par\vspace{.5em}
\noindent\textbf{Qualitative results.}
Figure~\ref{fig:task27_task70} presents representative examples
of successful and failed executions in whole-body coordination
and long-horizon tasks.
In (a), GR00T N1.7 opens the bin using the foot pedal but
fails to coordinate this action with the hand motion required
for block placement, resulting in task failure.
In (b), $\pi_{0.5}$ loses its grasp on the bottle while opening
the refrigerator door, preventing completion of the task sequence.
WB-WAM successfully completes both tasks in the illustrated rollouts.
These examples highlight the importance of temporal coordination
between upper- and lower-body actions, as well as maintaining
stable control across sequential subgoals in long-horizon tasks.

Overall, the quantitative and qualitative results
highlight WB-WAM's strong performance on our benchmark. One plausible contributor is its incorporation of large-scale
human whole-body motion data into pre-training~\cite{qin2026wbwam}.
These findings suggest the value of learning motion priors
from human whole-body data for humanoid loco-manipulation.

\subsection{High and Low-level Policy Integration}

% We further investigate how high- and low-level policies influence task execution performance. We adopt GR00T N1.7, which achieves the highest overall score, as the fixed high-level policy architecture and compare its integration with SONIC and ScaleBFM across all tasks. Each configuration uses an action interface and training targets matched to its controller. Table~\ref{tab:policy_integration} reports the results.
% The balance and contact coordination required for whole-body
% tasks depend on both appropriate high-level planning and
% accurate low-level execution.
To answer \text{Q2} in  ~\cref{Downstream},
we therefore examine high- and low-level policy integration
by introducing ScaleBFM~\cite{zeng2026scaling}, another
whole-body control foundation model.
We compare the SONIC and ScaleBFM configurations using
GR00T N1.7 and WB-WAM.

% \par\vspace{.5em}
\noindent\textbf{Policy interface and supervision.}
We adopt ScaleBFM's root-and-end-effector control mode.
The high-level policy retains the same visual, language,
and proprioceptive inputs as in the SONIC configuration,
while predicting reference body poses and hand commands:
\begin{equation}
    \hat{\mathbf{A}}_t =
    \pi_{\theta}
    \left(
        \mathbf{I}_t,
        \mathbf{l},
        \mathbf{s}_t
    \right),
    \qquad
    \hat{\mathbf{A}}_t \in \mathbb{R}^{47 \times 40}.
\end{equation}
Each predicted chunk spans 40 timesteps.
At each timestep, the output comprises target poses for
the pelvis, both ankles, and both wrists, each represented
by a 3D position and a 6D rotation representation,
together with two hand-closure commands.
All poses are expressed in a fixed frame anchored at the
pelvis's horizontal position and heading at time $t$,
with world-frame heights preserved.
Body-pose targets are obtained from recorded robot trajectories,
while hand commands are supervised by the binary open/close
targets recorded in the dataset.

\begin{figure}
    \centering
    \includegraphics[width=1.0\linewidth]{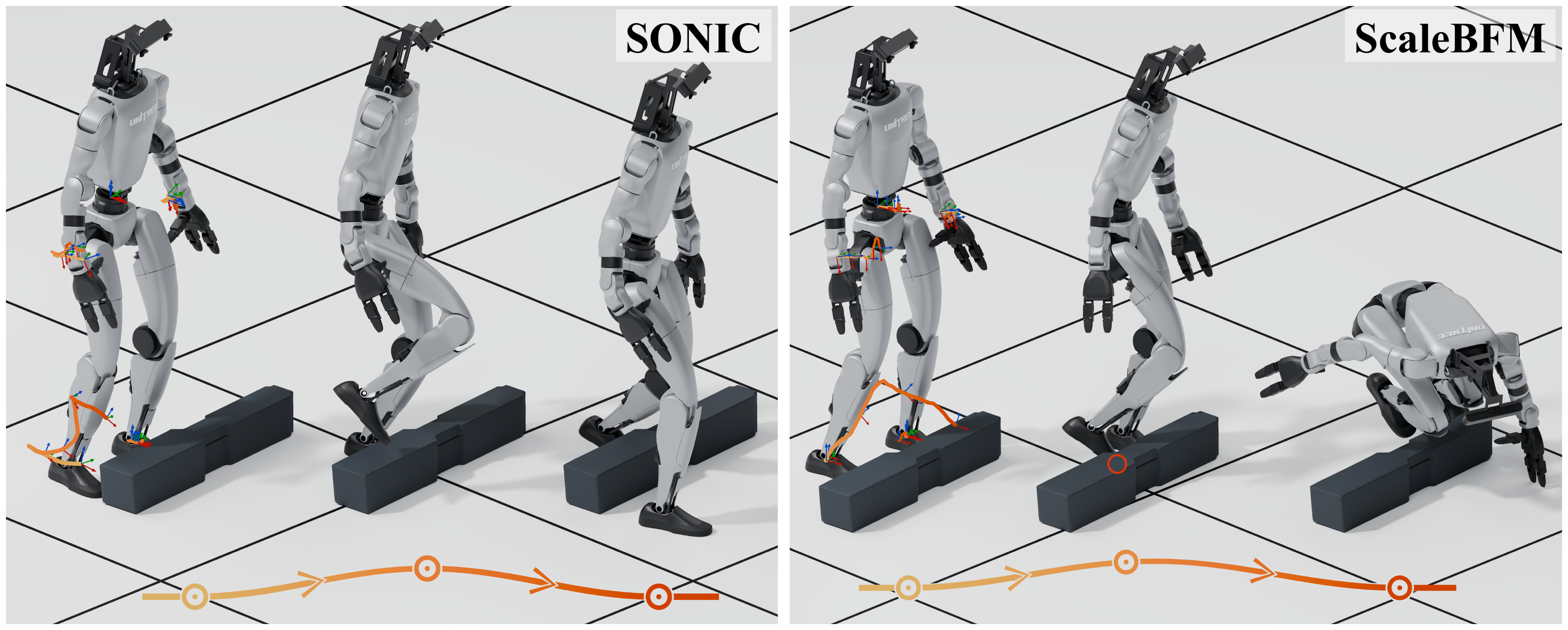}
    \caption{Planning and execution in obstacle crossing.
For both SONIC (left) and ScaleBFM (right), the first frame
shows the high-level motion plan, while the subsequent two
frames show the corresponding robot execution.}
    \label{fig:placeholder}
    \vspace{-10pt}
\end{figure}

% \begin{table}[t]
%     \centering
%     \small
%     \setlength{\tabcolsep}{2pt}
%     \renewcommand{\arraystretch}{1.1}
%     \caption{Evaluation scores (\%) of GR00T N1.7 and WB-WAM
% using ScaleBFM as the low-level controller.
% Category order and metrics follow
% Table~\ref{tab:policy_comparison}.}
%     \label{tab:policy_integration}
%     \begin{tabular*}{\columnwidth}
%         {@{\extracolsep{\fill}}lccccccc@{}}
%         \toprule
%         Tracker & LBC & PA & WBC & UBM & BC & LHE & Overall \\
%         \midrule
%         WB-WAM~\cite{qin2026wbwam}
%         & 52.73 & 9.60 & 26.67
%         & 19.13 & 10.72 & 7.18
%         & 21.32 \\
%         GR00T N1.7~\cite{nvidia2026gr00tn17}
%         & 40.18 & 14.00 & 12.67 & 19.39 & 7.22 & 4.87
%         & 17.35 \\
%         \bottomrule
%     \end{tabular*}
%     \vspace{-5pt}
% \end{table}

The evaluation results across all 121 tasks are summarized
in Table~\ref{tab:policy_integration}. Despite using the same high-level policy architecture,
the two configurations exhibit a substantial gap in task
execution performance.
To examine this gap, we select an obstacle-crossing task
with a pronounced difference in success rates for qualitative
analysis: 85\% for the SONIC configuration and 0\% for the
ScaleBFM configuration.
Figure~\ref{fig:placeholder} visualizes the motion plans
generated by the GR00T high-level policies and the corresponding
robot executions.
In both configurations, the high-level policy generates
an upward foot trajectory for obstacle crossing.
With ScaleBFM, however, the executed foot trajectory deviates
from the plan during lifting, leading to a collision with
the obstacle and a subsequent fall.

We then quantitatively compare the tracking performance
of the two low-level controllers.
Both controllers use their respective command inputs
described above.
We compute errors between the executed and target trajectories
throughout each 0.1~s window to quantify deviations in command
execution within a single planning interval.
We report five-point position error (5-PPE; pelvis,
wrists and ankles), whole-body mean per-joint position
error (MPJPE), root position error (RPE), and mean joint-angle
root-mean-square error (JAE).
As shown in Table~\ref{tab:short_horizon_tracking}, SONIC
achieves lower errors across all four metrics on our dataset,
consistent with its higher task-level scores.

\begin{figure*}[t]
    \centering
    \includegraphics[width=0.95\textwidth]
        {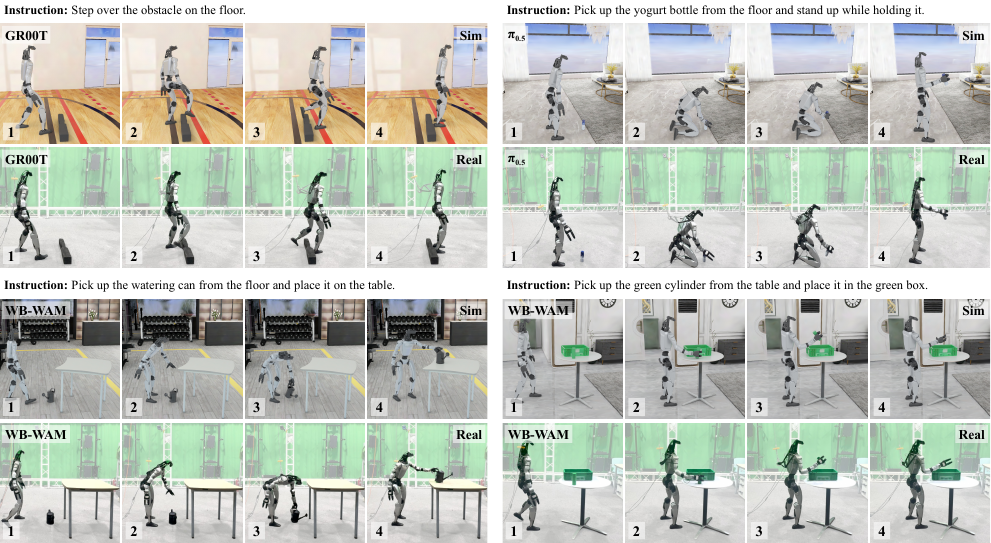}
    \caption{\textbf{Zero-shot sim-to-real transfer of three policies.}
For each task, the top and bottom rows show simulated
and real-world executions, respectively. The illustrated executions show strong consistency between
simulated and real-world motion trajectories.}
    \label{fig:sim2real}
    \vspace{-5pt}
\end{figure*}

\begin{figure}[t]
    \centering
    \includegraphics[width=0.9\linewidth]{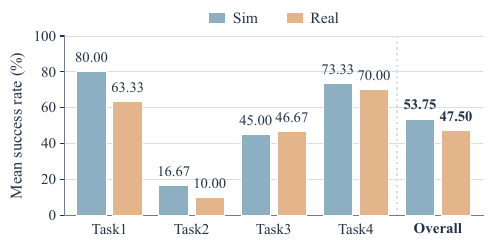}
    \vspace{-5pt}
    \caption{\textbf{Sim-to-real success rates.}
    Success rates (\%) in simulation (Sim) and on the physical robot (Real) across four tasks.
    Overall is the unweighted mean of the four task success rates.}
    \label{fig:sim_real_success}
    \vspace{-5pt}
\end{figure}

Overall, these results highlight the importance of low-level
tracking deviation for successful task completion.
Developing whole-body control foundation models that combine
robustness, agility, and precision is an important direction
for advancing humanoid loco-manipulation.
\begin{table}[t]
    \centering
    \small
    \setlength{\tabcolsep}{2pt}
    \renewcommand{\arraystretch}{1.1}
    \caption{Tracking errors over 0.1~s windows on dataset
    target trajectories. Lower is better ($\downarrow$);
    best results are shown in bold.}
    \label{tab:short_horizon_tracking}
    \begin{tabular*}{\columnwidth}
        {@{\extracolsep{\fill}}lcccc@{}}
        \toprule
        Tracker & 5-PPE (mm) & MPJPE (mm)
        & RPE (mm) & JAE ($^\circ$) \\
        \midrule
        SONIC~\cite{luo2026sonic}
        & \textbf{1.753}
        & \textbf{1.556}
        & \textbf{1.177}
        & \textbf{0.395} \\
        ScaleBFM~\cite{zeng2026scaling}
        & 6.895 & 7.561 & 7.690 & 3.030 \\
        \bottomrule
    \end{tabular*}
    \vspace{-5pt}
\end{table}

\subsection{Sim-to-real Transfer}
To assess how reliably our benchmark reflects real-world
policy performance, we evaluate our simulation-trained
policies \textbf{zero-shot} on the physical Unitree G1 robot.
We conduct real-world evaluation on four tasks:
\textbf{Task~1}, stepping over an obstacle;
\textbf{Task~2}, kneeling to pick up a bottle from the floor
and standing up while holding it;
\textbf{Task~3}, bending to pick up a watering can from the
floor and placing it on a table;
and \textbf{Task~4}, tabletop pick-and-place.
These tasks cover lower-body control, substantial postural
adaptation, and upper-body manipulation.

We also evaluate GR00T N1.7, $\pi_{0.5}$, and WB-WAM
on the corresponding tasks in simulation.
Figure~\ref{fig:sim2real} presents qualitative comparisons
between simulated and real-world task executions.
% The illustrated executions demonstrate successful zero-shot
% transfer on all four tasks.
The real-world executions closely reproduce the overall
action sequences and postural changes observed in simulation,
showing strong  consistency in whole-body motion
across the two domains.
Figure~\ref{fig:sim_real_success} compares the mean success
rates of the three policies on the four tasks in simulation
and the real world.
For real-world evaluation, we conduct 10 trials per task
for each policy.
This comparison provides a quantitative assessment of how
reliably our benchmark reflects real-world policy performance.

\subsection{Unseen-task Generalization}

We evaluate the trained policies on the unseen tasks
introduced in ~\cref{Downstream}.
Table~\ref{tab:unseen_task_generalization} summarizes their
performance under the object and compositional
generalization settings.

As shown in Table~\ref{tab:unseen_task_generalization},
GR00T N1.7 and WB-WAM rank first and second overall, respectively.
All four policies perform better on object generalization
than on compositional generalization, where scores remain
at or below 5\%.
These results highlight the difficulty of composing learned
whole-body skills to solve new tasks.
% This gap may reflect the different demands of the two settings: object generalization largely allows policies to reuse familiar motion patterns, whereas compositional generalization requires interpreting novel goal combinations and reorganizing learned skills into coherent execution sequences.
% These results suggest limitations in translating compositional instructions into whole-body behaviors, even when the constituent skills are represented in the training demonstrations.
The evaluated policies exhibit some generalization to changes
in objects and their visual appearance.
However, compositional generalization remains limited,
despite coverage of the constituent skills in the training data.

\begin{table}[t]
    \centering
    \small
    \setlength{\tabcolsep}{3pt}
    \renewcommand{\arraystretch}{1.1}
    \caption{Unseen-task generalization.
    Scores (\%) are averaged over four tasks per setting
    and all eight tasks for Overall.
    Higher is better ($\uparrow$); best results in each
    column are shown in bold.}
    \label{tab:unseen_task_generalization}
    \begin{tabular*}{\columnwidth}
        {@{\extracolsep{\fill}}lccc@{}}
        \toprule
        Policy
        & \shortstack{Object\\Generalization}
        & \shortstack{Compositional\\Generalization}
        & Overall \\
        \midrule
        $\pi_{0.5}$~\cite{black2025pi05}
        & 8.75 & 3.75 & 6.25 \\
        GR00T N1.7~\cite{nvidia2026gr00tn17}
        & \textbf{40.00} & \textbf{5.00} & \textbf{22.50} \\
        MotionWAM~\cite{zheng2026motionwam}
        & 10.00 & 0.00 & 5.00 \\
        WB-WAM~\cite{qin2026wbwam}
        & \textbf{40.00} & 1.25 & 20.63 \\
        \bottomrule
    \end{tabular*}
    \vspace{-5mm}
\end{table}

% \begin{table}[t]
%     \centering
%     \small
%     \setlength{\tabcolsep}{3pt}
%     \renewcommand{\arraystretch}{1.1}
%     \caption{Unseen-task generalization.
%     Scores (\%) are averaged over four tasks per setting
%     and all eight tasks for Overall.
%     Higher is better ($\uparrow$); best results in each
%     column are shown in bold.}
%     \label{tab:unseen_task_generalization}
%     \begin{tabular*}{\columnwidth}
%         {@{\extracolsep{\fill}}lccc@{}}
%         \toprule
%         Policy
%         & \shortstack{Object\\Generalization}
%         & \shortstack{Compositional\\Generalization}
%         & Overall \\
%         \midrule
%         $\pi_{0.5}$~\cite{black2025pi05}
%         & 8.75 & 3.75 & 6.25 \\
%         GR00T N1.7~\cite{nvidia2026gr00tn17}
%         & \textbf{40.00} & \textbf{5.00} & \textbf{22.50} \\
%         MotionWAM~\cite{zheng2026motionwam}
%         & 10.00 & 0.00 & 5.00 \\
%         WB-WAM~\cite{qin2026wbwam}
%         & \textbf{40.00} & 1.25 & 20.63 \\
%         \bottomrule
%     \end{tabular*}
% \end{table}

\section{Conclusion}

% We introduced \benchname, a simulation benchmark and
% demonstration dataset for humanoid whole-body loco-manipulation
% spanning 121 tasks.
% The benchmark emphasizes lower-body engagement, substantial
% postural adaptation, and coordinated interaction.
% Large-scale visual augmentation through 3DGS-based hybrid
% rendering broadens the dataset's visual coverage.
% We further demonstrate reliable zero-shot sim-to-real transfer
% on four tasks using the physical Unitree G1 robot.

% The four downstream studies highlight challenges in whole-body
% coordination and long-horizon execution, as well as the impact
% of low-level tracking deviations on task completion.
% Unseen-task evaluations further reveal limitations in the
% evaluated policies' ability to compose familiar skills
% to solve new tasks.
% These findings motivate pre-training with large-scale human
% whole-body motion data, developing robust, agile, and precise
% whole-body control models, and strengthening the alignment
% between language instructions, action skills, and task goals
% to improve compositional generalization.

We introduced \benchname, a simulation benchmark and
demonstration dataset covering 121 humanoid whole-body
loco-manipulation tasks.
The benchmark emphasizes active lower-body engagement,
substantial postural adaptation, and coordinated movements
of the legs, torso, and arms.
We enrich visual observations through 3DGS-based hybrid
rendering and visual augmentation.
Our experiments evaluate policy performance, high- and
low-level policy integration, and unseen-task generalization,
and demonstrate high-fidelity zero-shot sim-to-real transfer
on four tasks using the physical Unitree G1 robot.

{
    \small
    \bibliographystyle{ieeenat_fullname}
    \bibliography{main}
}

\appendix
\twocolumn[{
    \section{Benchmark Task Details}
    \begin{minipage}{\textwidth}
        \centering
        \includegraphics[width=0.94\linewidth]{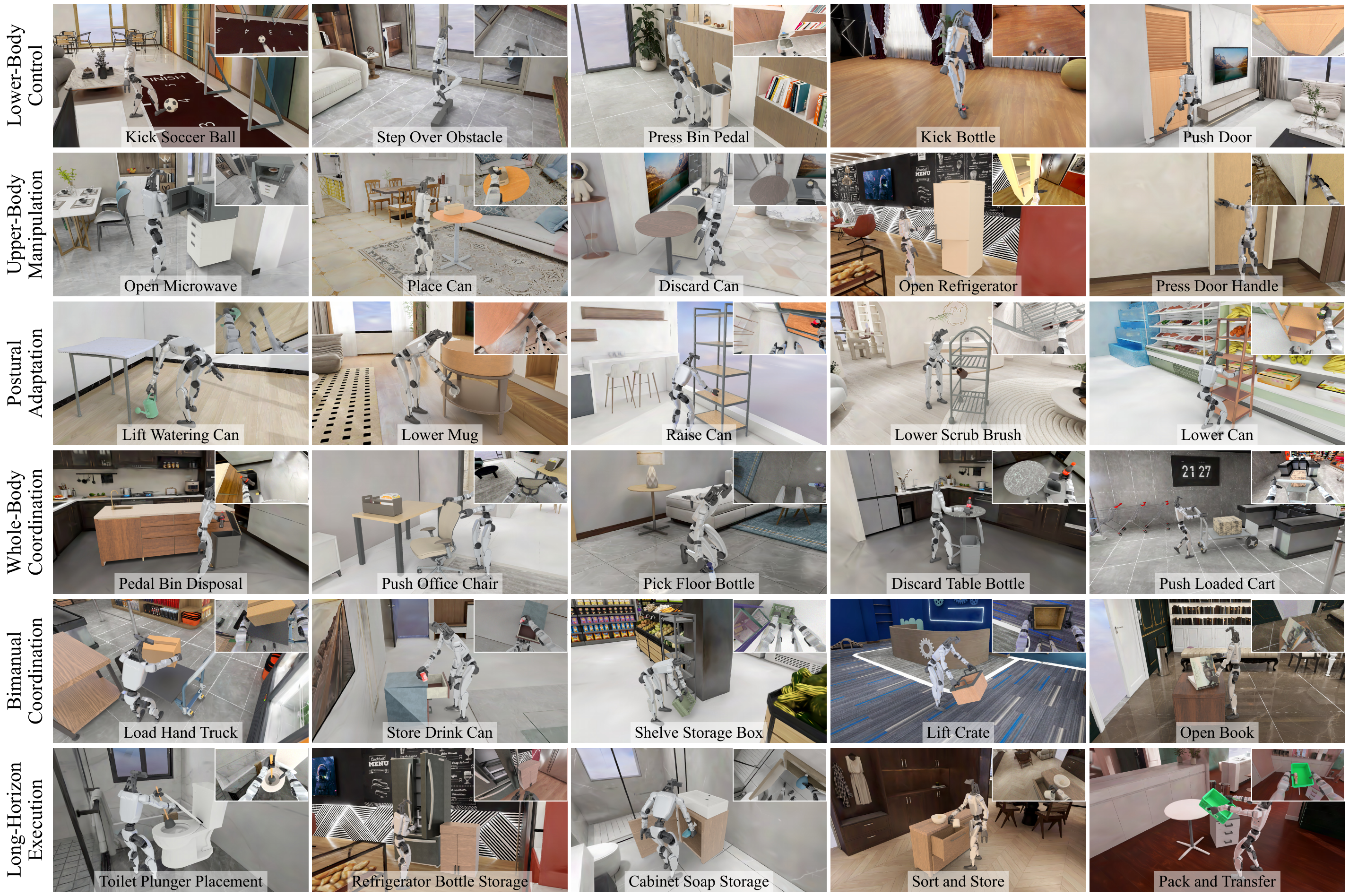}
        \captionsetup{hypcap=false}
        \captionof{figure}{
            \textbf{Representative tasks across the six categories of LocoMan.}
            Each row presents five tasks from the same category.
            The main images show third-person views of task execution,
            while the upper-right insets provide the corresponding
            egocentric observations.
        }
        \label{fig:task_examples}
    \end{minipage}
    \vspace{1em}
}]

\begin{figure*}[t]
    \centering
    \includegraphics[width=0.95\textwidth]{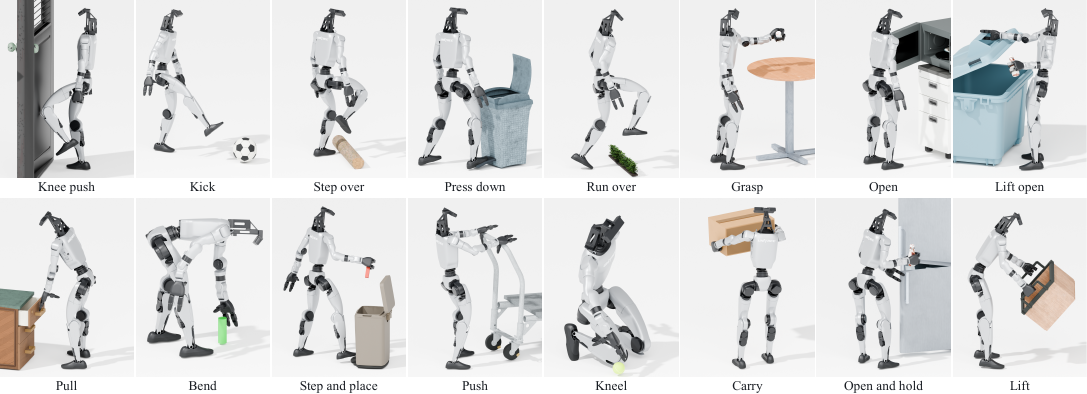}
    \caption{
        \textbf{Representative actions in LocoMan.}
        The examples illustrate lower-limb actions,
        postural adjustments, object manipulation,
        and coordinated bimanual and whole-body
        interactions across the task suite.
    }
    \label{fig:representative_actions}
\end{figure*}

\begin{figure*}[t]
    \centering
    \includegraphics[width=0.98\textwidth]{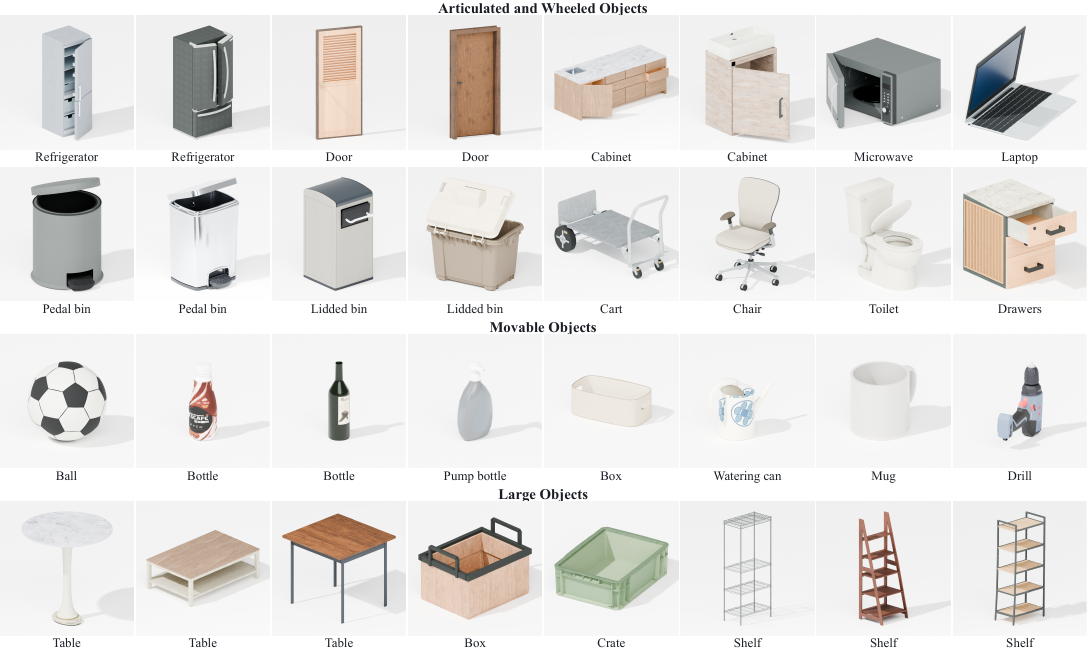}
    \caption{
        \textbf{Representative objects in LocoMan.}
        The examples include articulated and wheeled objects,
        movable objects, and large objects, illustrating
        the diversity of object geometries and interaction
        types across the task suite.
    }
    \label{fig:representative_objects}
\end{figure*}

\begin{figure*}[t]
    \centering
    \includegraphics[width=\textwidth]{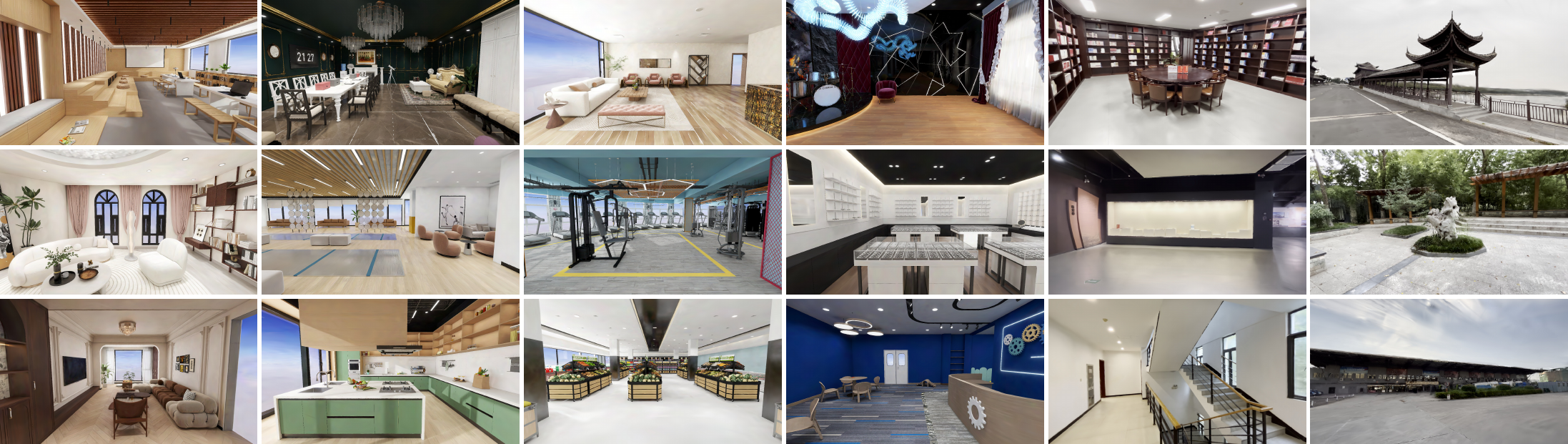}
    \caption{
        \textbf{Representative 3DGS scenes in LocoMan.}
        The examples are selected from a pool of 384 scenes
        encompassing both simulated and real-world environments
        and illustrate diverse indoor and outdoor settings.
    }
    \label{fig:gs_scenes}
\end{figure*}

\subsection{Task Suite Overview}
\label{sec:task_suite_overview}

LocoMan comprises 121 tasks organized into six categories
according to their primary execution requirements:
Lower-Body Control (22), Upper-Body Manipulation (23),
Postural Adaptation (25), Whole-Body Coordination (15),
Bimanual Coordination (23), and Long-Horizon Execution (13).
Each task is defined by its interaction objective, involved
objects, and goal conditions. Tasks with similar objectives
may involve different object instances or interaction
configurations. Although individual tasks may require
multiple capabilities, each is assigned to the category
that best reflects its primary execution requirement.

This categorization supports capability-specific evaluation
and helps interpret performance differences across distinct
execution requirements. The six categories are characterized
as follows.

\textbf{Lower-Body Control.}
These tasks emphasize lower-limb actions that directly
contribute to task completion, such as kicking a ball,
stepping over an obstacle, or pressing a pedal. Their
primary requirements concern foot placement and
lower-limb interaction with the environment.

\textbf{Upper-Body Manipulation.}
These tasks emphasize object interactions performed with
the arms and hands, including grasping objects and
operating articulated objects such as doors, drawers,
and lids. Object manipulation constitutes the primary
requirement, while other body movements may support
its execution.

\textbf{Postural Adaptation.}
These tasks emphasize substantial postural changes,
such as bending and squatting, to access and manipulate
objects at different heights. Their primary requirement
is maintaining balance while adapting the body
configuration to the interaction.

\textbf{Whole-Body Coordination.}
These tasks emphasize the coupling of upper- and
lower-body actions during an interaction. For example,
placing an object into a pedal-operated bin requires
coordinating foot operation with object placement,
making upper- and lower-body coordination central
to task completion.

\textbf{Bimanual Coordination.}
These tasks emphasize cooperation between the two arms,
including joint manipulation of an object and complementary
actions with distinct roles for each arm. Examples include
carrying a large object with both hands and holding an
object with one hand while opening a door with the other.

\textbf{Long-Horizon Execution.}
These tasks require the sequential completion of multiple
task-level subgoals, as illustrated by placing a drink
in a refrigerator and closing its door. Successful
execution depends on coordinating the constituent
interactions over the full task sequence.

Figure~\ref{fig:task_examples} presents representative tasks
from each category to illustrate these execution requirements.
The task specification format is described
in Sec.~\ref{sec:detailed_task_specifications}.

% ------------------------------------------------------------
% A.2. Detailed Task Specifications
% ------------------------------------------------------------

\subsection{Detailed Task Specifications}
\label{sec:detailed_task_specifications}

Figures~\ref{fig:representative_actions}
and~\ref{fig:representative_objects} present representative
actions and objects in LocoMan, respectively. These examples
illustrate the diversity of body motions and interaction
targets covered by the dataset.

Complete specifications for all 121 tasks are provided in
Appendix~\ref{sec:complete_task_specifications}
(Tables~\ref{tab:tasks_lower_body_control}--%
\ref{tab:tasks_long_horizon_execution}).
The tables are organized by task category, with each entry
specifying the task ID, involved objects, required actions,
and language instruction.
The \textit{Actions} field summarizes the required motions
and interactions, while the \textit{Instruction} field
specifies the task objective in natural language.

% ============================================================
% B. Visual Augmentation and Scene Diversity
% ============================================================

\section{Visual Augmentation and Scene Diversity}
\label{sec:visual_augmentation}

To increase visual diversity and support sim-to-real
transfer, we augment egocentric observations by varying
scene backgrounds, camera parameters, lighting, object
materials, and image appearance. We re-render recorded
trajectories using task-compatible backgrounds selected
from a pool of 384 3D Gaussian Splatting (3DGS) scenes,
covering both simulated and real-world environments.
Figure~\ref{fig:gs_scenes} presents representative scenes
from this pool, illustrating diverse indoor and outdoor
settings with varied spatial layouts and visual appearances.

We vary the brightness of the 3DGS backgrounds using
multiplicative factors in $[0.8, 1.2]$. For selected
spacious scenes, we additionally apply random rotations
with angles in $[0, 2\pi]$ to vary the background
orientation. Object appearance is augmented through
material perturbations: we add an offset in
$[-0.02, 0.02]$ to the albedo and multiply the material
roughness by a factor in $[0.8, 1.2]$.

We also perturb camera translation, rotation, and focal
length. For lighting, we randomly sample from several
thousand environment maps collected online and apply
random yaw rotations. Image appearance is further augmented through
brightness, contrast, saturation, and hue adjustments,
together with Gaussian noise and Gaussian blur.
Table~\ref{tab:visual_augmentation} summarizes the
augmentation settings and parameter ranges.

% ------------------------------------------------------------
% Visual Augmentation Table
% ------------------------------------------------------------

% Group labels replace the repeated component column, so the settings fit
% beside the discussion without scaling the table or adding a float-only page.
\begin{table}[!htbp]
    \centering
    \small
    \renewcommand{\arraystretch}{1.0}
    \setlength{\tabcolsep}{3pt}

        \caption{
            \textbf{Visual augmentation settings in LocoMan.}
            Scaling factors are multiplicative, whereas
            offsets are additive. Scene rotation is applied
            only to selected spacious 3DGS scenes.
        }
        \label{tab:visual_augmentation}

        \begin{tabularx}{\linewidth}{@{}>{\RaggedRight\arraybackslash}X
            >{\RaggedLeft\arraybackslash}p{0.40\linewidth}@{}}
            \toprule
            \textbf{Parameter}
            & \textbf{Setting / Range} \\
            \midrule

            \multicolumn{2}{@{}l@{}}{\textbf{3DGS scenes}} \\
            Number of scenes & 384 \\
            Scene sources & Simulated and real-world \\
            Background brightness scale & $[0.8, 1.2]$ \\
            Scene rotation angle & $[0, 2\pi]\,\mathrm{rad}$ \\

            \addlinespace[2pt]

            \multicolumn{2}{@{}l@{}}{\textbf{Camera}} \\
            Translation jitter & $\pm 2\,\mathrm{cm}$ \\
            Rotation jitter & $\pm 3^{\circ}$ \\
            Focal length perturbation & $\pm 2\%$ \\

            \addlinespace[2pt]

            \multicolumn{2}{@{}l@{}}{\textbf{Lighting}} \\
            % Environment maps & Several thousand \\
            Yaw rotation & $[-\pi, \pi]\,\mathrm{rad}$ \\

            \addlinespace[2pt]

            \multicolumn{2}{@{}l@{}}{\textbf{Object materials}} \\
            Albedo offset & $[-0.02, 0.02]$ \\
            Roughness scale & $[0.8, 1.2]$ \\

            \addlinespace[2pt]

            \multicolumn{2}{@{}l@{}}{\textbf{Image augmentation}} \\
            Brightness scale & $[0.8, 1.2]$ \\
            Contrast scale & $[0.8, 1.3]$ \\
            Saturation scale & $[0.7, 1.4]$ \\
            Hue offset & $[-0.05, 0.05]$ \\
            Gaussian noise std. & $[0, 0.05]$ \\
            Gaussian blur $\sigma$ & $[0, 1.0]$ \\

            \bottomrule
        \end{tabularx}
\end{table}

% ============================================================
% C. Training and Evaluation Details
% ============================================================

% Continue in the template's normal two-column flow.
\clearpage
% Emit this table after the Chapter C prose via \CTrainingTables.
\newcommand{\CTrainingTables}{%
\begin{table*}[!t]
    \centering
    \small
    \setlength{\tabcolsep}{4pt}
    \renewcommand{\arraystretch}{1.12}
    \begin{threeparttable}
        \caption{\textbf{Training hyperparameters and fine-tuning settings.}
            Global batch sizes are reported for 32 GPUs.
            All models use linear warmup followed by cosine learning-rate decay;
            warmup steps are counted in optimizer updates.
            LR: learning rate; LLM: large language model;
            VLM: vision-language model; VAE: variational autoencoder.}
        \label{tab:training_hyperparameters}
        % Retain these working values until the author's hyperparameter revision.
        \begin{tabularx}{\textwidth}{@{}>{\RaggedRight\arraybackslash}p{0.22\textwidth}
            *{6}{>{\Centering\arraybackslash}X}@{}}
            \toprule
            \textbf{Setting} & \textbf{GR00T N1.7} & $\boldsymbol{\pi_{0.5}}$
            & $\boldsymbol{\Psi_0}$ & \textbf{MotionWAM}
            & \textbf{OpenWAM} & \textbf{WB-WAM} \\
            \midrule
            Optimizer & AdamW & AdamW & AdamW & AdamW & AdamW & AdamW \\
            Mixed precision & BF16 & BF16 & BF16 & BF16 & BF16 & BF16 \\
            LR scheduler & Cosine & Cosine & Cosine & Cosine & Cosine & Cosine \\
            Batch size per GPU & 128 & 32 & 128 & 32 & 16 & 64 \\
            Global batch size & 4,096 & 1,024 & 4,096 & 1,024 & 512 & 2,048 \\
            Peak LR & $10^{-4}$ & $2.5\times10^{-5}$ & $10^{-4}$
            & $10^{-4}$ & $10^{-4}$ & $10^{-4}$ \\
            Peak LR (video) & --- & --- & --- & $10^{-5}$ & $10^{-5}$ & $10^{-4}$ \\
            Minimum LR & $1\times10^{-8}$ & $2.5\times10^{-6}$ & $1\times10^{-8}$
            & $5\times10^{-7}$ & $10^{-6}$ & $10^{-6}$ \\
            Weight decay & $10^{-5}$ & $10^{-5}$ & $10^{-5}$
            & $10^{-8}$ & $10^{-5}$ & $10^{-2}$ \\
            Warmup steps & 3,500 & 3,000 & 1,000 & 750 & 750 & 750 \\
            \midrule
            Trainable modules
            & Projector and action module
            & All parameters
            & Action module
            & Video and action modules
            & Video and action modules
            & Video and action experts \\
            \addlinespace[3pt]
            Frozen modules
            & Vision encoder and LLM
            & None
            & VLM and CLIP text encoder
            & Text encoder and VAE
            & Text encoder and VAE
            & Text encoder and VAE \\
            \bottomrule
        \end{tabularx}
    \end{threeparttable}
\end{table*}
}

\section{Training and Evaluation Details}
\label{sec:training_and_evaluation_details}

\subsection{Training Details}
\label{sec:training_details}

Our training configurations are reported in
Table~\ref{tab:training_hyperparameters}.
We follow the official fine-tuning protocol of each model
to determine which parameters are trainable or frozen.
Training losses stabilized for all six policies.
The main benchmark uses the latest saved checkpoint from each training run. Sim-to-real experiments use separate checkpoints, with identical policy weights across simulated and real-world evaluations.

% Evidence and task-ID mapping: .paper-evidence/c2-evaluation-20261124.json.
% Author revision (2026-11-24): GR00T N1.7 and Psi0 use 10 Hz;
% the remaining policies use 5 Hz. Time limits are based on each task's
% mean demonstration duration. The requested fall-termination wording
% retains the numeric thresholds without the former task-subset qualifier.
% Author threshold revision (2026-11-24): lifting >20 cm, except >=10 cm
% for Tasks 50/86/104; hinge opening >=30 degrees and drawer opening >=10 cm,
% including E; bin lid opening >30 degrees.

\subsection{Evaluation Protocol}
\label{sec:evaluation_protocol}

This subsection describes evaluation on the 121 benchmark tasks.
The unseen tasks and their results are described in
Section~\ref{sec:unseen_task_details}.

\newcommand{\CEvaluationTables}{%
\begin{table*}[!t]
    \centering
    \small
    \setlength{\tabcolsep}{5pt}
    \renewcommand{\arraystretch}{1.12}
    \caption{\textbf{Success predicates and task-specific thresholds.}
        Task IDs and target objects follow
        Section~\ref{sec:complete_task_specifications}.
        The evaluator subset
        $\mathcal{E}=\{5,9,23,24,26,30,32,36,38,40,45,50,72,74,77,78,80,82,
        84,85,86,92,104,105,109,112,114,117\}$
        uses a positional tolerance $\delta=8$\,mm;
        the other tasks use $\delta=30$\,mm.
        All policies use the same predicates for a given task.
        Placement predicates use collision geometry expressed in the
        receiver's local frame.}
    \label{tab:evaluation_predicates}
    \begin{tabularx}{\textwidth}{@{}>{\RaggedRight\arraybackslash}p{0.20\textwidth}
        >{\RaggedRight\arraybackslash}X@{}}
        \toprule
        \textbf{Predicate} & \textbf{Acceptance criterion} \\
        \midrule
        Object insertion
        & The projected bounding-box center lies inside the receiving
          cavity's footprint, within $\delta$.
          The object bottom lies between the cavity floor and rim, within
          $\delta$. For $\mathcal{E}$, the bottom must be at least 5\,mm
          below the rim; where a physical ceiling is present, the object
          top must also remain below it, within $\delta$. \\
        Surface placement
        & The projected object geometry overlaps the target footprint,
          and its bottom is within $\delta$ of the support height.
          Task~92 instead requires upward supporting contact with the
          hand-truck platform. \\
        Object lifting
        & The object bottom rises by more than 20\,cm, with hand contact
          or a hand within 10\,cm of its collision bounding box.
          Tasks~50, 86, and 104 require a rise of at least 10\,cm,
          non-foot robot contact, and no load-bearing environmental support. \\
        Joint opening
        & Hinge rotation reaches at least $30^{\circ}$ or drawer displacement
          reaches at least 10\,cm in the opening direction.
          The same thresholds apply to $\mathcal{E}$,
          with the joint remaining within its limits. \\
        Joint closing
        & The joint is within $15^{\circ}$ (hinge) or 3\,cm (slide) of its
          closed position; the corresponding tolerances for $\mathcal{E}$
          are $10^{\circ}$ and 2.5\,cm.
          The laptop in Task~36 uses a target angle of $-1.25$\,rad
          with a $10^{\circ}$ tolerance. \\
        Bin lid opening
        & The lid angle exceeds $30^{\circ}$; foot contact is not required
          by this predicate. \\
        Pickup and standing
        & Tasks~71, 75, 79, and 83 satisfy the lifting predicate while
          the pelvis is at least 0.50\,m above the floor and its local
          vertical axis has a world-vertical component of at least 0.65. \\
        Obstacle crossing
        & In Tasks~3, 7, 11, 17, 19, and 21, the pelvis and both foot
          centers pass the obstacle's far boundary, within $\delta$,
          while the pelvis remains within its lateral corridor. \\
        Ball in goal
        & In Tasks~1 and 13, the ball center lies behind the goal line
          and inside the goal opening and depth, within $\delta$. \\
        Cylinder kicking
        & Task~9 requires prior foot contact, at least 5\,cm of object
          displacement along the initial robot heading, and an object
          bottom between $-\delta$ and 4\,cm relative to the floor. \\
        Chair pushing
        & Tasks~77 and 85 require prior robot contact and a reduction in
          chair--desk distance of at least
          $\min(5\,\mathrm{cm},0.1d_0)$, where $d_0$ is the initial distance. \\
        Stool carrying
        & After pickup, Task~104 requires horizontal displacement of at
          least 5\,cm for both the stool and the pelvis, while the stool
          continues to satisfy the lifting predicate. \\
        \bottomrule
    \end{tabularx}
\end{table*}

\begin{table*}[!t]
    \centering
    \small
    \setlength{\tabcolsep}{5pt}
    \renewcommand{\arraystretch}{1.16}
    \caption{\textbf{Long-horizon subgoals and episode time limits.}
        IDs match the task specifications in
        Section~\ref{sec:complete_task_specifications}.
        $K_i$ is the number of scored subgoals, and $T_i$ is the time limit
        in simulated seconds after warmup.
        Arrows indicate the scoring order, with implied prerequisites
        handled as described in Section~\ref{sec:evaluation_protocol}.
        Closing all relevant refrigerator door leaves in Task~118
        counts as one subgoal.}
    \label{tab:long_horizon_subgoals}
    \begin{tabularx}{\textwidth}{@{}r >{\RaggedRight\arraybackslash}X r r@{}}
        \toprule
        \textbf{Task ID} & \textbf{Scored subgoals} & $\boldsymbol{K_i}$ & $\boldsymbol{T_i}$\,(s) \\
        \midrule
        109 & Open upper refrigerator door $\to$ place bottle inside
            $\to$ close door & 3 & 42.0 \\
        110 & Place mug in basket $\to$ lift loaded basket & 2 & 37.5 \\
        111 & Open toilet lid $\to$ place plunger in toilet bowl & 2 & 35.0 \\
        112 & Place red block in trash bin $\to$ place bottle in crate & 2 & 28.0 \\
        113 & Lift soap dispenser $\to$ place it in sink cabinet & 2 & 40.0 \\
        114 & Open lower refrigerator door $\to$ open middle drawer
            $\to$ place bottle in drawer $\to$ close drawer $\to$ close door & 5 & 44.0 \\
        115 & Open drawer $\to$ place bottle in basket
            $\to$ place loaded basket on table & 3 & 48.0 \\
        116 & Remove tube from cabinet $\to$ close cabinet door
            $\to$ place tube in sink & 3 & 48.0 \\
        117 & Place cylinder in trash bin $\to$ place bottle in crate & 2 & 56.0 \\
        118 & Open refrigerator $\to$ place wine bottle inside
            $\to$ close refrigerator doors & 3 & 42.0 \\
        119 & Place candle in bowl $\to$ place mug in upper-left drawer
            $\to$ close drawer & 3 & 41.0 \\
        120 & Place bottle in basket $\to$ open bin lid
            $\to$ place red block in bin & 3 & 45.0 \\
        121 & Open lower refrigerator door $\to$ open bottom drawer & 2 & 20.0 \\
        \bottomrule
    \end{tabularx}
\end{table*}
}

\noindent\textbf{Rollout execution.}
GR00T N1.7 and $\Psi_0$, which have lower inference latency,
use a 10\,Hz inference frequency; the remaining policies use 5\,Hz.
Rollouts end upon success or a task-specific deadline of 10--58\,s,
with the deadline determined by the mean duration of demonstrations
collected for that task.
Each task's deadline is shared across policies and measured in
simulation time after warmup.
Rollouts also terminate when a pelvis height below 0.4\,m or
vertical-axis alignment below 0.25 is observed continuously for 0.5\,s.

\noindent\textbf{Task success criteria.}
Table~\ref{tab:evaluation_predicates} defines the predicates for the
objects and targets specified in Section~\ref{sec:complete_task_specifications}.
Success is latched at the first matching control step, without an
additional holding or settling interval.
Task~24 requires prior opening; Task~104 requires prior pickup;
Task~105 requires prior opening and insertion.
Their scores remain binary.

\noindent\textbf{Long-horizon task decomposition.}
Table~\ref{tab:long_horizon_subgoals} specifies two to five scored
subgoals for each long-horizon task.
Tasks~109, 112, 114, and 117 require the listed order.
Other tasks track ordered partial progress, with final semantic
success also crediting implied prerequisites.
Task~115 credits the highest observed stage and its prerequisites.
Full credit always requires the task's complete success predicate.
Ordered partial progress does not credit initially satisfied later
subgoals; for example, Task~116 credits cabinet closing only after
object removal.

\noindent\textbf{Score aggregation.}
Let $b_{ij}\in\{0,1\}$ indicate full success for rollout $j$ of task $i$,
and let $c_{ij}$ be its credited subgoal count.
The rollout score is
\begin{equation}
    s_{ij} =
    \begin{cases}
        b_{ij}, & i\in\{1,\ldots,108\},\\
        c_{ij}/K_i, & i\in\{109,\ldots,121\}.
    \end{cases}
    \label{eq:evaluation_rollout_score}
\end{equation}
Thus $c_{ij}=K_i$ if and only if $b_{ij}=1$.
The task score $S_i=\frac{1}{20}\sum_{j=1}^{20}s_{ij}$ is a success rate
for the first five categories and a mean subgoal completion rate for
Long-Horizon Execution.
Category scores average task scores within each category;
the overall score is $\frac{1}{121}\sum_{i=1}^{121}S_i$.
Scores are reported as percentages, with equal weight per task.

\subsection{Per-Task Evaluation Results}
\label{sec:per_task_evaluation}

Tables~\ref{tab:task_results_lower_body_control}--\ref{tab:task_results_long_horizon_execution}
provide a task-level breakdown for the six policies.
Task IDs follow Section~\ref{sec:complete_task_specifications}.
We report success rates for the first five categories and mean
subgoal completion rates for Long-Horizon Execution.
In each table, Overall is the unweighted mean across tasks in that category.

\newcommand{\CResultsTables}{%
\begin{table*}[!t]
    \centering
    \small
    \setlength{\tabcolsep}{4pt}
    \renewcommand{\arraystretch}{0.95}
    \caption{\textbf{Per-task results for Lower-Body Control.} Success rates (\%) are reported for Tasks~1--22. Overall is the mean over these 22 tasks. Best scores in each row are bold, including ties. }
    \label{tab:task_results_lower_body_control}
    \begin{tabular*}{\textwidth}{@{\extracolsep{\fill}}rcccccc@{}}
        \toprule
        \textbf{Task ID} & \textbf{GR00T N1.7} & $\boldsymbol{\pi_{0.5}}$ & $\boldsymbol{\Psi_0}$ & \textbf{MotionWAM} & \textbf{OpenWAM} & \textbf{WB-WAM} \\
        \midrule
        1 & \textbf{80.00} & 55.00 & 45.00 & 35.00 & 20.00 & 65.00 \\
        2 & 95.00 & \textbf{100.00} & 90.00 & 60.00 & 95.00 & 95.00 \\
        3 & \textbf{95.00} & 90.00 & 90.00 & 90.00 & 80.00 & 90.00 \\
        4 & 90.00 & \textbf{95.00} & 85.00 & \textbf{95.00} & 90.00 & 85.00 \\
        5 & 70.00 & 0.00 & 50.00 & 25.00 & 35.00 & \textbf{95.00} \\
        6 & 85.00 & \textbf{95.00} & \textbf{95.00} & 85.00 & \textbf{95.00} & 90.00 \\
        7 & 85.00 & 25.00 & \textbf{100.00} & 45.00 & 85.00 & 85.00 \\
        8 & \textbf{95.00} & 85.00 & 90.00 & \textbf{95.00} & 90.00 & 90.00 \\
        9 & \textbf{90.00} & 75.00 & 0.00 & 45.00 & 10.00 & 45.00 \\
        10 & 95.00 & 85.00 & \textbf{100.00} & \textbf{100.00} & 95.00 & 95.00 \\
        11 & \textbf{95.00} & \textbf{95.00} & 90.00 & 90.00 & \textbf{95.00} & 90.00 \\
        12 & 95.00 & \textbf{100.00} & 90.00 & 90.00 & 95.00 & \textbf{100.00} \\
        13 & 20.00 & \textbf{70.00} & 30.00 & 40.00 & 30.00 & 30.00 \\
        14 & \textbf{95.00} & \textbf{95.00} & \textbf{95.00} & \textbf{95.00} & \textbf{95.00} & 85.00 \\
        15 & 90.00 & 85.00 & 90.00 & 90.00 & \textbf{100.00} & \textbf{100.00} \\
        16 & 85.00 & \textbf{95.00} & 80.00 & 85.00 & \textbf{95.00} & \textbf{95.00} \\
        17 & \textbf{95.00} & 40.00 & 90.00 & 30.00 & 90.00 & 85.00 \\
        18 & \textbf{95.00} & 80.00 & 90.00 & 90.00 & 90.00 & \textbf{95.00} \\
        19 & 85.00 & \textbf{95.00} & 90.00 & 65.00 & 85.00 & \textbf{95.00} \\
        20 & \textbf{95.00} & 85.00 & \textbf{95.00} & 85.00 & \textbf{95.00} & 85.00 \\
        21 & 95.00 & 30.00 & 85.00 & 40.00 & 85.00 & \textbf{100.00} \\
        22 & \textbf{100.00} & 85.00 & 95.00 & 95.00 & 90.00 & 90.00 \\
        \midrule
        \textbf{Overall} & \textbf{87.50} & 75.45 & 80.23 & 71.36 & 79.09 & 85.68 \\
        \bottomrule
    \end{tabular*}
\end{table*}

\begin{table*}[!t]
    \centering
    \small
    \setlength{\tabcolsep}{4pt}
    \renewcommand{\arraystretch}{0.95}
    \caption{\textbf{Per-task results for Upper-Body Manipulation.} Success rates (\%) are reported for Tasks~23--45. Overall is the mean over these 23 tasks. Best scores in each row are bold, including ties.}
    \label{tab:task_results_upper_body_manipulation}
    \begin{tabular*}{\textwidth}{@{\extracolsep{\fill}}rcccccc@{}}
        \toprule
        \textbf{Task ID} & \textbf{GR00T N1.7} & $\boldsymbol{\pi_{0.5}}$ & $\boldsymbol{\Psi_0}$ & \textbf{MotionWAM} & \textbf{OpenWAM} & \textbf{WB-WAM} \\
        \midrule
        23 & 30.00 & \textbf{95.00} & 10.00 & 80.00 & 55.00 & 90.00 \\
        24 & \textbf{70.00} & 5.00 & \textbf{70.00} & 5.00 & 45.00 & 50.00 \\
        25 & 50.00 & 55.00 & 30.00 & 25.00 & 20.00 & \textbf{95.00} \\
        26 & 25.00 & \textbf{75.00} & 10.00 & 40.00 & 20.00 & \textbf{75.00} \\
        27 & 65.00 & \textbf{90.00} & 30.00 & 25.00 & 55.00 & \textbf{90.00} \\
        28 & 45.00 & 55.00 & 65.00 & 65.00 & 70.00 & \textbf{85.00} \\
        29 & 75.00 & 65.00 & 35.00 & 30.00 & 10.00 & \textbf{95.00} \\
        30 & 85.00 & 90.00 & 45.00 & \textbf{100.00} & 35.00 & 95.00 \\
        31 & 70.00 & 30.00 & 15.00 & 45.00 & 15.00 & \textbf{85.00} \\
        32 & \textbf{30.00} & 5.00 & 0.00 & 5.00 & 0.00 & 15.00 \\
        33 & 65.00 & 70.00 & 20.00 & 50.00 & 30.00 & \textbf{95.00} \\
        34 & \textbf{75.00} & 45.00 & 30.00 & 15.00 & 70.00 & 50.00 \\
        35 & 95.00 & \textbf{100.00} & 45.00 & 80.00 & 80.00 & 90.00 \\
        36 & 10.00 & 0.00 & 0.00 & 5.00 & 0.00 & \textbf{15.00} \\
        37 & 35.00 & 40.00 & 5.00 & 5.00 & 45.00 & \textbf{95.00} \\
        38 & 15.00 & 5.00 & 0.00 & 0.00 & 15.00 & \textbf{20.00} \\
        39 & 80.00 & 65.00 & 35.00 & 55.00 & 20.00 & \textbf{100.00} \\
        40 & \textbf{100.00} & 90.00 & 55.00 & 85.00 & 40.00 & 90.00 \\
        41 & 70.00 & 40.00 & 10.00 & 30.00 & 30.00 & \textbf{90.00} \\
        42 & 65.00 & \textbf{85.00} & 0.00 & 10.00 & 0.00 & 80.00 \\
        43 & 45.00 & 85.00 & 10.00 & 5.00 & 55.00 & \textbf{90.00} \\
        44 & 15.00 & 90.00 & 75.00 & 70.00 & 35.00 & \textbf{95.00} \\
        45 & 10.00 & \textbf{60.00} & 0.00 & 10.00 & 0.00 & 15.00 \\
        \midrule
        \textbf{Overall} & 53.26 & 58.26 & 25.87 & 36.52 & 32.39 & \textbf{73.91} \\
        \bottomrule
    \end{tabular*}
\end{table*}

\begin{table*}[!t]
    \centering
    \small
    \setlength{\tabcolsep}{4pt}
    \renewcommand{\arraystretch}{0.95}
    \caption{\textbf{Per-task results for Postural Adaptation.} Success rates (\%) are reported for Tasks~46--70. Overall is the mean over these 25 tasks. Best scores in each row are bold, including ties.}
    \label{tab:task_results_postural_adaptation}
    \begin{tabular*}{\textwidth}{@{\extracolsep{\fill}}rcccccc@{}}
        \toprule
        \textbf{Task ID} & \textbf{GR00T N1.7} & $\boldsymbol{\pi_{0.5}}$ & $\boldsymbol{\Psi_0}$ & \textbf{MotionWAM} & \textbf{OpenWAM} & \textbf{WB-WAM} \\
        \midrule
        46 & \textbf{60.00} & 15.00 & 0.00 & 0.00 & 20.00 & 30.00 \\
        47 & 0.00 & \textbf{50.00} & 25.00 & 25.00 & 10.00 & 30.00 \\
        48 & \textbf{50.00} & 35.00 & 5.00 & 15.00 & 5.00 & 35.00 \\
        49 & 65.00 & 60.00 & 15.00 & 60.00 & 45.00 & \textbf{90.00} \\
        50 & 20.00 & 35.00 & 15.00 & 40.00 & 10.00 & \textbf{50.00} \\
        51 & \textbf{0.00} & \textbf{0.00} & \textbf{0.00} & \textbf{0.00} & \textbf{0.00} & \textbf{0.00} \\
        52 & 30.00 & 25.00 & 5.00 & 20.00 & 0.00 & \textbf{40.00} \\
        53 & 20.00 & 25.00 & 10.00 & 15.00 & 0.00 & \textbf{60.00} \\
        54 & \textbf{50.00} & 20.00 & 5.00 & 15.00 & 20.00 & 30.00 \\
        55 & 65.00 & 30.00 & 5.00 & 15.00 & 5.00 & \textbf{70.00} \\
        56 & 30.00 & 10.00 & 10.00 & 0.00 & 10.00 & \textbf{35.00} \\
        57 & 80.00 & \textbf{90.00} & 30.00 & 60.00 & 50.00 & 75.00 \\
        58 & 5.00 & 5.00 & 10.00 & 0.00 & 0.00 & \textbf{25.00} \\
        59 & 65.00 & 50.00 & 15.00 & 20.00 & 15.00 & \textbf{80.00} \\
        60 & 15.00 & \textbf{25.00} & 10.00 & 15.00 & 0.00 & 20.00 \\
        61 & 15.00 & 45.00 & 35.00 & 25.00 & 15.00 & \textbf{80.00} \\
        62 & 45.00 & \textbf{60.00} & 0.00 & 25.00 & 0.00 & 55.00 \\
        63 & 55.00 & \textbf{100.00} & 5.00 & 75.00 & 35.00 & 95.00 \\
        64 & \textbf{60.00} & 20.00 & 0.00 & 25.00 & 0.00 & 55.00 \\
        65 & 65.00 & 70.00 & 30.00 & 40.00 & 0.00 & \textbf{90.00} \\
        66 & \textbf{70.00} & 55.00 & 10.00 & 30.00 & 0.00 & 60.00 \\
        67 & \textbf{15.00} & 5.00 & 0.00 & 5.00 & 0.00 & \textbf{15.00} \\
        68 & 40.00 & 55.00 & 0.00 & 30.00 & 10.00 & \textbf{60.00} \\
        69 & \textbf{35.00} & 0.00 & 0.00 & 0.00 & 0.00 & 0.00 \\
        70 & 0.00 & \textbf{95.00} & 35.00 & 65.00 & 45.00 & \textbf{95.00} \\
        \midrule
        \textbf{Overall} & 38.20 & 39.20 & 11.00 & 24.80 & 11.80 & \textbf{51.00} \\
        \bottomrule
    \end{tabular*}
\end{table*}

\begin{table*}[!t]
    \centering
    \small
    \setlength{\tabcolsep}{4pt}
    \renewcommand{\arraystretch}{0.95}
    \caption{\textbf{Per-task results for Whole-Body Coordination.} Success rates (\%) are reported for Tasks~71--85. Overall is the mean over these 15 tasks. Best scores in each row are bold, including ties. }
    \label{tab:task_results_whole_body_coordination}
    \begin{tabular*}{\textwidth}{@{\extracolsep{\fill}}rcccccc@{}}
        \toprule
        \textbf{Task ID} & \textbf{GR00T N1.7} & $\boldsymbol{\pi_{0.5}}$ & $\boldsymbol{\Psi_0}$ & \textbf{MotionWAM} & \textbf{OpenWAM} & \textbf{WB-WAM} \\
        \midrule
        71 & 5.00 & \textbf{15.00} & 0.00 & 10.00 & \textbf{15.00} & 0.00 \\
        72 & 10.00 & 5.00 & 5.00 & \textbf{55.00} & 5.00 & 45.00 \\
        73 & 65.00 & 90.00 & 55.00 & \textbf{100.00} & 20.00 & 95.00 \\
        74 & 20.00 & 35.00 & 5.00 & 15.00 & 10.00 & \textbf{85.00} \\
        75 & \textbf{15.00} & 10.00 & 5.00 & 10.00 & \textbf{15.00} & 10.00 \\
        76 & 15.00 & \textbf{30.00} & 5.00 & 0.00 & 15.00 & 20.00 \\
        77 & 85.00 & 50.00 & 20.00 & 60.00 & 50.00 & \textbf{95.00} \\
        78 & 10.00 & 35.00 & 25.00 & 5.00 & 5.00 & \textbf{50.00} \\
        79 & 5.00 & 0.00 & 5.00 & 10.00 & 0.00 & \textbf{15.00} \\
        80 & 30.00 & 20.00 & 15.00 & 5.00 & 5.00 & \textbf{85.00} \\
        81 & \textbf{100.00} & \textbf{100.00} & \textbf{100.00} & 90.00 & \textbf{100.00} & \textbf{100.00} \\
        82 & 15.00 & 30.00 & 15.00 & 15.00 & 5.00 & \textbf{50.00} \\
        83 & 0.00 & \textbf{15.00} & 5.00 & \textbf{15.00} & \textbf{15.00} & 10.00 \\
        84 & 25.00 & \textbf{95.00} & 5.00 & 55.00 & 45.00 & 90.00 \\
        85 & 65.00 & 70.00 & 70.00 & 75.00 & 65.00 & \textbf{85.00} \\
        \midrule
        \textbf{Overall} & 31.00 & 40.00 & 22.33 & 34.67 & 24.67 & \textbf{55.67} \\
        \bottomrule
    \end{tabular*}
\end{table*}

\begin{table*}[!t]
    \centering
    \small
    \setlength{\tabcolsep}{4pt}
    \renewcommand{\arraystretch}{0.95}
    \caption{\textbf{Per-task results for Bimanual Coordination.} Success rates (\%) are reported for Tasks~86--108. Overall is the mean over these 23 tasks. Best scores in each row are bold, including ties. }
    \label{tab:task_results_bimanual_coordination}
    \begin{tabular*}{\textwidth}{@{\extracolsep{\fill}}rcccccc@{}}
        \toprule
        \textbf{Task ID} & \textbf{GR00T N1.7} & $\boldsymbol{\pi_{0.5}}$ & $\boldsymbol{\Psi_0}$ & \textbf{MotionWAM} & \textbf{OpenWAM} & \textbf{WB-WAM} \\
        \midrule
        86 & 65.00 & 10.00 & 5.00 & 15.00 & 5.00 & \textbf{85.00} \\
        87 & 85.00 & \textbf{95.00} & 15.00 & 70.00 & 20.00 & 90.00 \\
        88 & 90.00 & 90.00 & 25.00 & 65.00 & 45.00 & \textbf{95.00} \\
        89 & \textbf{35.00} & 15.00 & 5.00 & 0.00 & 0.00 & \textbf{35.00} \\
        90 & 90.00 & 60.00 & 5.00 & 55.00 & 25.00 & \textbf{95.00} \\
        91 & 20.00 & \textbf{85.00} & 5.00 & 60.00 & 45.00 & \textbf{85.00} \\
        92 & 40.00 & 65.00 & 0.00 & \textbf{90.00} & 0.00 & \textbf{90.00} \\
        93 & 5.00 & 85.00 & 35.00 & 65.00 & 65.00 & \textbf{90.00} \\
        94 & 0.00 & \textbf{35.00} & 5.00 & 10.00 & 5.00 & 10.00 \\
        95 & 75.00 & 55.00 & 10.00 & 20.00 & 20.00 & \textbf{95.00} \\
        96 & 0.00 & 0.00 & 0.00 & 0.00 & 0.00 & \textbf{5.00} \\
        97 & \textbf{70.00} & 20.00 & 10.00 & 30.00 & 20.00 & 40.00 \\
        98 & 60.00 & 20.00 & 30.00 & 10.00 & 10.00 & \textbf{90.00} \\
        99 & 55.00 & \textbf{100.00} & 15.00 & 55.00 & 45.00 & \textbf{100.00} \\
        100 & 25.00 & 20.00 & 20.00 & 25.00 & \textbf{60.00} & 30.00 \\
        101 & 5.00 & 15.00 & 0.00 & 5.00 & 0.00 & \textbf{20.00} \\
        102 & 45.00 & \textbf{80.00} & 5.00 & 65.00 & 0.00 & 65.00 \\
        103 & \textbf{35.00} & 20.00 & 0.00 & 30.00 & 5.00 & \textbf{35.00} \\
        104 & 20.00 & 25.00 & 0.00 & 15.00 & 0.00 & \textbf{40.00} \\
        105 & \textbf{25.00} & 5.00 & 0.00 & 5.00 & 0.00 & 20.00 \\
        106 & 5.00 & 0.00 & 0.00 & 0.00 & 0.00 & \textbf{10.00} \\
        107 & 70.00 & 45.00 & 10.00 & 55.00 & 30.00 & \textbf{85.00} \\
        108 & 60.00 & 35.00 & 0.00 & 10.00 & 10.00 & \textbf{65.00} \\
        \midrule
        \textbf{Overall} & 42.61 & 42.61 & 8.70 & 32.83 & 17.83 & \textbf{59.78} \\
        \bottomrule
    \end{tabular*}
\end{table*}

\begin{table*}[!t]
    \centering
    \small
    \setlength{\tabcolsep}{4pt}
    \renewcommand{\arraystretch}{0.95}
    \caption{\textbf{Per-task results for Long-Horizon Execution.} Mean subgoal completion rates (\%) are reported for Tasks~109--121. Overall is the mean over these 13 tasks. Best scores in each row are bold, including ties. }
    \label{tab:task_results_long_horizon_execution}
    \begin{tabular*}{\textwidth}{@{\extracolsep{\fill}}rcccccc@{}}
        \toprule
        \textbf{Task ID} & \textbf{GR00T N1.7} & $\boldsymbol{\pi_{0.5}}$ & $\boldsymbol{\Psi_0}$ & \textbf{MotionWAM} & \textbf{OpenWAM} & \textbf{WB-WAM} \\
        \midrule
        109 & 31.67 & 15.00 & 13.33 & 33.33 & 21.67 & \textbf{80.00} \\
        110 & 27.50 & 32.50 & 5.00 & 2.50 & 2.50 & \textbf{37.50} \\
        111 & 47.50 & 17.50 & 17.50 & 40.00 & 12.50 & \textbf{52.50} \\
        112 & 32.50 & 45.00 & 17.50 & 30.00 & 47.50 & \textbf{77.50} \\
        113 & \textbf{35.00} & 2.50 & 0.00 & 2.50 & 0.00 & 10.00 \\
        114 & \textbf{31.00} & 9.00 & 1.00 & 13.00 & 4.00 & 29.00 \\
        115 & \textbf{43.33} & 33.33 & 26.67 & 33.33 & 13.33 & \textbf{43.33} \\
        116 & 0.00 & 3.33 & 0.00 & 1.67 & 0.00 & \textbf{33.33} \\
        117 & 0.00 & 0.00 & 2.50 & 2.50 & 5.00 & \textbf{20.00} \\
        118 & \textbf{36.67} & 3.33 & 0.00 & 6.67 & 0.00 & 16.67 \\
        119 & \textbf{43.33} & 26.67 & 10.00 & 5.00 & 6.67 & 35.00 \\
        120 & 8.33 & 15.00 & 0.00 & 8.33 & 10.00 & \textbf{36.67} \\
        121 & 27.50 & 47.50 & 37.50 & 17.50 & 50.00 & \textbf{75.00} \\
        \midrule
        \textbf{Overall} & 28.03 & 19.28 & 10.08 & 15.10 & 13.32 & \textbf{42.04} \\
        \bottomrule
    \end{tabular*}
\end{table*}
}

% Sources and numerical verification: .paper-evidence/c4-unseen-20261124.json.

\subsection{Unseen-Task Generalization}
\label{sec:unseen_task_details}

We construct eight unseen tasks (U1--U8), four each for object and
compositional generalization as defined in the main paper.
Configuration IDs and results are listed in Table~\ref{tab:unseen_task_results}.

\noindent\textbf{Object generalization (U1--U4).}
These tasks retain the manipulation goal while changing the manipulated
or receiving object, covering new instances and new object--goal
combinations using assets from other training tasks.

\emph{U1: Basket from floor to table.}
In Task~64, we replace the watering can with Task~57's shopping basket
and retain the destination table, preserving the floor-to-table goal
with a different object.

\emph{U2: Box from cabinet to square table.}
We replace Task~108's round destination table with Task~27's square
table, preserving cabinet-to-table transfer while changing the receiving
geometry.

\emph{U3: Water bottle from table to basket.}
Replacing Task~27's cylinder with Task~26's bottle asset tests object
and appearance generalization under the existing table-to-container
placement goal.

\emph{U4: Wooden toy house to a lower shelf.}
We replace Task~70's beverage can with a newly constructed wooden toy
house, introducing a new object instance and geometry--material
combination while preserving the shelf-transfer goal.

\Needspace{6\baselineskip}
\noindent\textbf{Compositional generalization (U5--U8).}
These tasks extend or recombine familiar goals through new placement
destinations, additional goals after pickup, or ordered transitions
between locomotion and manipulation.

\emph{U5: Box from floor to table.}
Adding Task~27's square table in front of Task~88's box extends floor
pickup to box transport and tabletop placement in one execution.

\emph{U6: Box from cabinet to shelf.}
We replace Task~108's table with Task~106's shelving unit, targeting
the second shelf from the bottom. This requires a new sequence of
cabinet-top pickup and shelf placement.

\emph{U7: Pick up a watering can and open a door.}
We combine Task~46's floor-pickup scene with Task~15's unlocked hinged
door. The instruction requires picking up the can and then kicking
the door open while holding it, combining manipulation and door opening
under a carrying constraint.

\emph{U8: Cross a log and pick up a watering can.}
In Task~11, we place Task~46's watering can beyond the log in the
crossing corridor. The task combines obstacle crossing and pickup,
with success requiring this order.

\newcommand{\CUnseenTables}{%
\begin{table*}[!t]
    \centering
    \small
    \setlength{\tabcolsep}{4pt}
    \renewcommand{\arraystretch}{1.08}
    \caption{\textbf{Per-task success rates on unseen tasks.}
        Values (\%) report full-task success over 20 rollouts per task.
        U1--U8 identify the unseen tasks; parenthesized numbers are their
        Sonic~1.1 configuration IDs. $T$ is the time limit in simulation seconds.
        Each setting mean averages four tasks; Overall averages all eight.
        Best values in each row are bold, including ties.}
    \label{tab:unseen_task_results}
    \begin{tabularx}{\textwidth}{@{}l >{\RaggedRight\arraybackslash}X r cccc@{}}
        \toprule
        \textbf{Task ID} & \textbf{Task} & $\boldsymbol{T}$\,(s)
        & \textbf{GR00T N1.7} & $\boldsymbol{\pi_{0.5}}$
        & \textbf{MotionWAM} & \textbf{WB-WAM} \\
        \midrule
        \multicolumn{7}{@{}l}{\textbf{Object Generalization}} \\
        U1 (102) & Basket: floor to table & 25 & \textbf{55.00} & 10.00 & 10.00 & 45.00 \\
        U2 (103) & Box: cabinet to square table & 25 & \textbf{15.00} & 0.00 & 0.00 & \textbf{15.00} \\
        U3 (106) & Water bottle: table to basket & 25 & 15.00 & 10.00 & 30.00 & \textbf{35.00} \\
        U4 (107) & Wooden toy house: lower shelf & 25 & \textbf{75.00} & 15.00 & 0.00 & 65.00 \\
        \multicolumn{3}{@{}l}{\textbf{Object mean}} & \textbf{40.00} & 8.75 & 10.00 & \textbf{40.00} \\
        \midrule
        \multicolumn{7}{@{}l}{\textbf{Compositional Generalization}} \\
        U5 (104) & Box: floor to table & 30 & \textbf{5.00} & 0.00 & 0.00 & 0.00 \\
        U6 (105) & Box: cabinet to shelf & 30 & \textbf{5.00} & 0.00 & 0.00 & 0.00 \\
        U7 (109) & Pick up can, then open door & 35 & 5.00 & \textbf{15.00} & 0.00 & 5.00 \\
        U8 (110) & Cross log, then pick up can & 30 & \textbf{5.00} & 0.00 & 0.00 & 0.00 \\
        \multicolumn{3}{@{}l}{\textbf{Compositional mean}} & \textbf{5.00} & 3.75 & 0.00 & 1.25 \\
        \midrule
        \multicolumn{3}{@{}l}{\textbf{Overall}} & \textbf{22.50} & 6.25 & 5.00 & 20.63 \\
        \bottomrule
    \end{tabularx}
\end{table*}
}

% Collect Chapter C tables after all of its two-column prose.
\clearpage
\begingroup
\makeatletter
\setlength{\@fptop}{0pt}
\setlength{\@dblfptop}{0pt}
\makeatother
\CTrainingTables
\CEvaluationTables
\CUnseenTables
\CResultsTables
\clearpage
\endgroup

% ============================================================
% D. Complete Task Specifications
% ============================================================

\clearpage
\onecolumn
\section{Complete Task Specifications}
\label{sec:complete_task_specifications}

% LocoMan: complete task tables, version 3.
% Source: locoman_appendix_task_specifications_v3.md
% Contains all 121 tasks, preserving the source order and wording.
% Add these packages to the main document preamble:
%   \usepackage{booktabs,longtable,array,ragged2e,needspace}
% Insert in the final Complete Task Specifications section with:
%   \input{sec/locoman_task_tables}
% Supports both one-column and two-column documents.
% In two-column mode, the task tables switch to full-width pages and then restore two columns.
% Do not wrap it in a table, table*, minipage, resizebox, or adjustbox.
% Font changes are local to these tables.
% Author-only source notes and ID mappings are retained as comments below.

\begingroup
% Save the surrounding column mode before entering the long tables.
% The local finishing macro ends this group before restoring two columns.
\makeatletter
\if@twocolumn
    \def\LocoManFinishTables{\endgroup\twocolumn}
    \onecolumn
    % Reset the page height after pending double-column floats are flushed.
    \clearpage
\else
    \let\LocoManFinishTables\endgroup
\fi
\makeatother

\small
\setlength{\tabcolsep}{4pt}
\renewcommand{\arraystretch}{1.04}
\setlength{\LTleft}{0pt}
% Keep the full-width table left aligned, with stretch for caption's zero-width box.
\setlength{\LTright}{0pt plus 1fill}
\setlength{\LTcapwidth}{\linewidth}
\setlength{\LTpre}{0.7\baselineskip}
\setlength{\LTpost}{0.7\baselineskip}
\ifdefined\LocoManTaskContentWidth\else
    \newlength{\LocoManTaskContentWidth}
\fi
\setlength{\LocoManTaskContentWidth}{\dimexpr\linewidth-6\tabcolsep\relax}

% Lower-Body Control
% Keep the caption, header, and several task rows together.
\Needspace{10\baselineskip}
\begin{longtable}{@{}
    >{\centering\arraybackslash}p{0.07\LocoManTaskContentWidth}
    >{\RaggedRight\arraybackslash}p{0.26\LocoManTaskContentWidth}
    >{\RaggedRight\arraybackslash}p{0.30\LocoManTaskContentWidth}
    >{\RaggedRight\arraybackslash}p{0.37\LocoManTaskContentWidth}
    @{}}
    \caption{Detailed task specifications for \textbf{Lower-Body Control} (22 tasks; Task IDs~1--22).}
    \label{tab:tasks_lower_body_control} \\
    \toprule
    \textbf{Task ID} & \textbf{Objects} & \textbf{Actions} & \textbf{Instruction} \\
    \midrule
    \endfirsthead

    \caption[]{Detailed task specifications for \textbf{Lower-Body Control} (continued).} \\
    \toprule
    \textbf{Task ID} & \textbf{Objects} & \textbf{Actions} & \textbf{Instruction} \\
    \midrule
    \endhead

    \midrule
    \multicolumn{4}{@{}r@{}}{\textit{Continued on next page}} \\
    \endfoot

    \bottomrule
    \endlastfoot

    1
    & Soccer ball; goal
    & Approach the ball; kick toward the goal
    & Kick the soccer ball into the goal. \\[2pt]

    2
    & Rectangular pedal bin
    & Press the pedal to open the lid
    & Step on the pedal to open the trash bin. \\[2pt]

    3
    & Low barrier
    & Raise the leg; step over the barrier
    & Step over the low barrier on the floor. \\[2pt]

    4
    & Cylindrical pedal bin
    & Step on the pedal; open the lid
    & Open the trash bin using its foot pedal. \\[2pt]

    5
    & Hinged door
    & Raise the knee; push the door open
    & Push the door open with your knee. \\[2pt]

    6
    & Pedal bin with a yellow lid
    & Press the foot pedal; raise the lid
    & Press down on the pedal to open the bin lid. \\[2pt]

    7
    & Low barrier
    & Run up; step over the barrier; regain balance
    & Run up to the barrier, step over it, and stand still. \\[2pt]

    8
    & Metal pedal bin
    & Open the lid with the foot pedal
    & Use the foot pedal to open the trash bin. \\[2pt]

    9
    & Bottle
    & Swing the leg; kick the bottle forward
    & Kick the bottle forward along the floor. \\[2pt]

    10
    & Round pedal bin
    & Step on the pedal to raise the lid
    & Open the bin lid by pressing the pedal. \\[2pt]

    11
    & Log
    & Step over the log
    & Step over the log on the ground. \\[2pt]

    12
    & Green pedal bin
    & Press the pedal to open the lid
    & Step on the trash bin pedal to lift the lid. \\[2pt]

    13
    & Soccer ball; goal
    & Approach the ball; kick it into the goal
    & Kick the ball into the goal. \\[2pt]

    14
    & Cylindrical metal pedal bin
    & Press the foot pedal; open the lid
    & Open the trash bin with the foot pedal. \\[2pt]

    15
    & Door
    & Raise the leg; push the door open
    & Use your leg to push the door open. \\[2pt]

    16
    & Rectangular pedal bin
    & Step on the pedal; raise the lid
    & Press the pedal to raise the trash bin lid. \\[2pt]

    17
    & Low triangular barrier
    & Run up; step across the barrier; stabilize
    & Take a running start, step over the triangular barrier, and finish standing upright. \\[2pt]

    18
    & Blue-grey pedal bin
    & Open the lid by pressing the pedal
    & Step on the foot pedal to open the lid. \\[2pt]

    19
    & Low barbed-wire obstacle
    & Step across the wire obstacle
    & Step over the low barbed-wire obstacle. \\[2pt]

    20
    & Wheeled pedal bin
    & Press the pedal to open the lid
    & Open the trash bin by stepping on its pedal. \\[2pt]

    21
    & Low shrubs
    & Run up; step over the shrubs; regain balance
    & Run up to the shrubs, step over them, and stand still. \\[2pt]

    22
    & Pedal bin
    & Step on the pedal; open the lid
    & Use your foot to press the pedal and open the bin. \\[2pt]

\end{longtable}

% Upper-Body Manipulation
% Keep the caption, header, and several task rows together.
\Needspace{10\baselineskip}
\begin{longtable}{@{}
    >{\centering\arraybackslash}p{0.07\LocoManTaskContentWidth}
    >{\RaggedRight\arraybackslash}p{0.26\LocoManTaskContentWidth}
    >{\RaggedRight\arraybackslash}p{0.30\LocoManTaskContentWidth}
    >{\RaggedRight\arraybackslash}p{0.37\LocoManTaskContentWidth}
    @{}}
    \caption{Detailed task specifications for \textbf{Upper-Body Manipulation} (23 tasks; Task IDs~23--45).}
    \label{tab:tasks_upper_body_manipulation} \\
    \toprule
    \textbf{Task ID} & \textbf{Objects} & \textbf{Actions} & \textbf{Instruction} \\
    \midrule
    \endfirsthead

    \caption[]{Detailed task specifications for \textbf{Upper-Body Manipulation} (continued).} \\
    \toprule
    \textbf{Task ID} & \textbf{Objects} & \textbf{Actions} & \textbf{Instruction} \\
    \midrule
    \endhead

    \midrule
    \multicolumn{4}{@{}r@{}}{\textit{Continued on next page}} \\
    \endfoot

    \bottomrule
    \endlastfoot

    23
    & Drink can; storage box; round table
    & Pick up the can; place it in the box
    & Put the drink can from the table into the storage box. \\[2pt]

    24
    & Microwave
    & Pull the door open; push it closed
    & Open the microwave door, then close it. \\[2pt]

    25
    & Bottle; blue crate; round table
    & Grasp and lift the bottle; place it in the crate
    & Pick up the bottle from the table and place it in the crate. \\[2pt]

    26
    & Bottle; round table; open trash bin
    & Pick up the bottle; drop it into the bin
    & Put the bottle from the round table into the trash bin. \\[2pt]

    27
    & Cylinder; basket; table
    & Lift the cylinder; lower it into the basket
    & Place the cylinder from the table into the basket. \\[2pt]

    28
    & Drawer cabinet
    & Grasp the handle; pull the top drawer open
    & Open the top drawer of the cabinet. \\[2pt]

    29
    & Cola bottle; cardboard box; round table
    & Pick up the bottle; put it in the box
    & Move the cola bottle from the table into the cardboard box. \\[2pt]

    30
    & Refrigerator
    & Grasp the handle; open the lower door
    & Open the lower refrigerator door. \\[2pt]

    31
    & Mug; crate; table
    & Lift the mug; place it inside the crate
    & Take the mug from the table and put it in the crate. \\[2pt]

    32
    & Drink can; round table; lidded trash bin
    & Pick up the can; lift the lid; put the can in the bin
    & Put the can from the table into the trash bin, opening the lid first. \\[2pt]

    33
    & Bottle; green crate; round table
    & Pick up the bottle; place it in the crate
    & Put the bottle from the table into the crate. \\[2pt]

    34
    & Door with a lever handle
    & Press down the handle; push the door open
    & Press the door handle down and push the door open. \\[2pt]

    35
    & Red block; storage box; round table
    & Grasp the block; lift and place it in the box
    & Place the red block from the table into the storage box. \\[2pt]

    36
    & Laptop; workbench
    & Lower the screen; close the laptop
    & Close the laptop on the workbench. \\[2pt]

    37
    & Cylinder; crate; round table
    & Pick up the cylinder; place it in the crate
    & Move the cylinder from the table into the crate. \\[2pt]

    38
    & Bottle; table; lidded trash bin
    & Lift the bottle; open the lid; place the bottle inside
    & Open the trash bin lid and put the bottle from the table inside. \\[2pt]

    39
    & Bottle; storage tub; round table
    & Lift the bottle; set it inside the tub
    & Place the bottle from the table in the storage tub. \\[2pt]

    40
    & Refrigerator
    & Pull the handle to open the upper door
    & Pull open the upper door of the refrigerator. \\[2pt]

    41
    & Cola bottle; storage box; two tables
    & Lift the bottle; move it to the other table; place it in the box
    & Move the cola bottle from the round table into the box on the other table. \\[2pt]

    42
    & Candle; cabinet; wastebasket
    & Pick up the candle; place it in the wastebasket
    & Put the candle from the cabinet into the wastebasket. \\[2pt]

    43
    & Green cylinder; crate; round table
    & Lift the cylinder; put it in the crate
    & Pick up the cylinder on the table and put it in the crate. \\[2pt]

    44
    & Door with a lever handle
    & Lower the handle; push the door open
    & Push the door open after pressing down the handle. \\[2pt]

    45
    & Bottle; cabinet; lidded trash bin
    & Take the bottle; lift the lid; put the bottle in the bin
    & Take the bottle from the cabinet and put it in the trash bin. \\[2pt]

\end{longtable}

% Postural Adaptation
% Keep the caption, header, and several task rows together.
\Needspace{10\baselineskip}
\begin{longtable}{@{}
    >{\centering\arraybackslash}p{0.07\LocoManTaskContentWidth}
    >{\RaggedRight\arraybackslash}p{0.26\LocoManTaskContentWidth}
    >{\RaggedRight\arraybackslash}p{0.30\LocoManTaskContentWidth}
    >{\RaggedRight\arraybackslash}p{0.37\LocoManTaskContentWidth}
    @{}}
    \caption{Detailed task specifications for \textbf{Postural Adaptation} (25 tasks; Task IDs~46--70).}
    \label{tab:tasks_postural_adaptation} \\
    \toprule
    \textbf{Task ID} & \textbf{Objects} & \textbf{Actions} & \textbf{Instruction} \\
    \midrule
    \endfirsthead

    \caption[]{Detailed task specifications for \textbf{Postural Adaptation} (continued).} \\
    \toprule
    \textbf{Task ID} & \textbf{Objects} & \textbf{Actions} & \textbf{Instruction} \\
    \midrule
    \endhead

    \midrule
    \multicolumn{4}{@{}r@{}}{\textit{Continued on next page}} \\
    \endfoot

    \bottomrule
    \endlastfoot

    46
    & Watering can
    & Bend down; grasp the handle; lift the can
    & Pick up the watering can from the floor. \\[2pt]

    47
    & Drawer cabinet
    & Bend down; grasp the handle; pull the drawer open
    & Open the bottom drawer of the cabinet. \\[2pt]

    48
    & Watering can; square table
    & Bend down; lift the can; place it on the table
    & Move the watering can from the floor onto the table. \\[2pt]

    49
    & Drink can; wire shelving unit
    & Pick up the can; bend down; place it one shelf lower
    & Move the can to the shelf immediately below it. \\[2pt]

    50
    & Watering can; low table
    & Bend forward; grasp the handle; lift the can
    & Pick up the watering can from the low table. \\[2pt]

    51
    & Tall green cylinder
    & Bend down; grasp and lift the cylinder
    & Lift the cylinder from the floor. \\[2pt]

    52
    & Watering can; square table
    & Pick up the can from the floor; set it on the table
    & Pick up the watering can and place it on the table. \\[2pt]

    53
    & Mug; table with a lower shelf
    & Lift the mug; bend down; place it on the lower shelf
    & Put the mug from the tabletop onto the shelf underneath. \\[2pt]

    54
    & Watering can; table
    & Bend down; pick up the can; place it on the table
    & Take the watering can from the floor and set it on the table. \\[2pt]

    55
    & Drink can; shelving unit
    & Grasp the can; lift it to the next shelf
    & Place the can on the shelf immediately above it. \\[2pt]

    56
    & Watering can
    & Bend down; grip the handle; pick up the can
    & Lift the watering can off the floor. \\[2pt]

    57
    & Shopping basket
    & Bend down; grasp the handle; lift the basket
    & Pick up the shopping basket from the floor. \\[2pt]

    58
    & Watering can; table
    & Grasp the handle; lift the can from the floor; set it on the table
    & Put the watering can from the floor on the table. \\[2pt]

    59
    & Scrub brush; shelving cart
    & Pick up the brush; lower it to the bottom shelf
    & Move the scrub brush from the cart's top shelf to its bottom shelf. \\[2pt]

    60
    & Watering can; round table
    & Bend down; lift the can; place it on the table
    & Pick up the watering can from the floor and put it on the table. \\[2pt]

    61
    & Bowl; coffee table
    & Bend forward; reach for the bowl; lift it
    & Pick up the bowl from the coffee table. \\[2pt]

    62
    & Watering can; tall cabinet
    & Bend down; lift the can; set it on the cabinet
    & Move the watering can from the floor to the top of the cabinet. \\[2pt]

    63
    & Drink can; ladder shelf
    & Lift the can; lower it onto the next shelf
    & Put the can one shelf lower. \\[2pt]

    64
    & Watering can; rectangular table
    & Pick up the can from the floor; place it on the table
    & Lift the watering can from the floor onto the table. \\[2pt]

    65
    & Basket; table
    & Lift the basket; bend down; set it on the floor
    & Move the basket from the table to the floor. \\[2pt]

    66
    & Watering can; round table
    & Bend down; grasp and lift the can; place it on the table
    & Pick up the watering can from the ground and set it on the table. \\[2pt]

    67
    & Potato; bed; trash bin
    & Reach for the potato; pick it up; toss it into the bin
    & Throw the potato on the bed into the trash bin. \\[2pt]

    68
    & Watering can; rectangular table
    & Lift the can from the floor; set it on the tabletop
    & Move the watering can from the floor to the table. \\[2pt]

    69
    & Kettle; table with a lower shelf
    & Lift the kettle; bend down; place it on the lower shelf
    & Move the kettle from the tabletop to the lower shelf. \\[2pt]

    70
    & Drink can; tall shelving unit
    & Pick up the can; move it down one shelf
    & Move the can down to the next shelf. \\[2pt]

\end{longtable}

% Whole-Body Coordination
% Keep the caption, header, and several task rows together.
\Needspace{10\baselineskip}
\begin{longtable}{@{}
    >{\centering\arraybackslash}p{0.07\LocoManTaskContentWidth}
    >{\RaggedRight\arraybackslash}p{0.26\LocoManTaskContentWidth}
    >{\RaggedRight\arraybackslash}p{0.30\LocoManTaskContentWidth}
    >{\RaggedRight\arraybackslash}p{0.37\LocoManTaskContentWidth}
    @{}}
    \caption{Detailed task specifications for \textbf{Whole-Body Coordination} (15 tasks; Task IDs~71--85).}
    \label{tab:tasks_whole_body_coordination} \\
    \toprule
    \textbf{Task ID} & \textbf{Objects} & \textbf{Actions} & \textbf{Instruction} \\
    \midrule
    \endfirsthead

    \caption[]{Detailed task specifications for \textbf{Whole-Body Coordination} (continued).} \\
    \toprule
    \textbf{Task ID} & \textbf{Objects} & \textbf{Actions} & \textbf{Instruction} \\
    \midrule
    \endhead

    \midrule
    \multicolumn{4}{@{}r@{}}{\textit{Continued on next page}} \\
    \endfoot

    \bottomrule
    \endlastfoot

    71
    & Yogurt drink bottle
    & Kneel down; pick up the bottle; stand up
    & Pick up the yogurt drink bottle from the floor and stand up holding it. \\[2pt]

    72
    & Cola bottle; round table; pedal bin
    & Pick up the bottle; press the pedal; place the bottle in the bin
    & Use the foot pedal to open the bin and put the cola bottle from the table inside. \\[2pt]

    73
    & Cart; garage
    & Grasp the handle; walk forward while pushing the cart
    & Push the cart into the garage. \\[2pt]

    74
    & Hourglass; workbench with drawers
    & Pick up the hourglass; bend down; place it in the bottom drawer
    & Put the hourglass from the workbench into the bottom drawer. \\[2pt]

    75
    & Tennis ball
    & Kneel; grasp the ball; rise to standing
    & Pick up the tennis ball from the floor, then stand up with it. \\[2pt]

    76
    & Red block; cabinet; pedal bin
    & Take the block; press the pedal; put the block in the bin
    & Put the red block from the cabinet into the trash bin using the foot pedal. \\[2pt]

    77
    & Office chair; desk
    & Hold the chair; walk forward and push it toward the desk
    & Push the office chair toward the desk. \\[2pt]

    78
    & Small rack; workbench with drawers
    & Lift the rack; bend down; lower it into the drawer
    & Move the rack from the workbench into its bottom drawer. \\[2pt]

    79
    & Citrus drink bottle
    & Kneel down; lift the bottle; stand up holding it
    & Pick up the citrus drink bottle from the ground and return to standing. \\[2pt]

    80
    & Cola bottle; cabinet; pedal bin
    & Lift the bottle; hold down the pedal; put the bottle inside
    & Step on the bin pedal and place the cola bottle from the cabinet inside. \\[2pt]

    81
    & Cart; box; garage
    & Grip the handle; push the loaded cart into the garage
    & Push the cart carrying the box into the garage. \\[2pt]

    82
    & Handheld scanner; workbench with drawers
    & Pick up the scanner; bend down; place it in the drawer
    & Place the scanner from the workbench in the bottom drawer. \\[2pt]

    83
    & Coffee bottle
    & Kneel; pick up the bottle; return to standing
    & Pick up the coffee bottle from the floor, then stand up with it. \\[2pt]

    84
    & Cola bottle; round table; pedal bin
    & Pick up the bottle; step on the pedal; lower the bottle into the bin
    & Put the cola bottle from the table into the bin using the foot pedal. \\[2pt]

    85
    & Office chair; desk
    & Grasp the chair; push it closer to the desk
    & Move the office chair toward the desk by pushing it. \\[2pt]

\end{longtable}

% Bimanual Coordination
% Keep the caption, header, and several task rows together.
\Needspace{10\baselineskip}
\begin{longtable}{@{}
    >{\centering\arraybackslash}p{0.07\LocoManTaskContentWidth}
    >{\RaggedRight\arraybackslash}p{0.26\LocoManTaskContentWidth}
    >{\RaggedRight\arraybackslash}p{0.30\LocoManTaskContentWidth}
    >{\RaggedRight\arraybackslash}p{0.37\LocoManTaskContentWidth}
    @{}}
    \caption{Detailed task specifications for \textbf{Bimanual Coordination} (23 tasks; Task IDs~86--108).}
    \label{tab:tasks_bimanual_coordination} \\
    \toprule
    \textbf{Task ID} & \textbf{Objects} & \textbf{Actions} & \textbf{Instruction} \\
    \midrule
    \endfirsthead

    \caption[]{Detailed task specifications for \textbf{Bimanual Coordination} (continued).} \\
    \toprule
    \textbf{Task ID} & \textbf{Objects} & \textbf{Actions} & \textbf{Instruction} \\
    \midrule
    \endhead

    \midrule
    \multicolumn{4}{@{}r@{}}{\textit{Continued on next page}} \\
    \endfoot

    \bottomrule
    \endlastfoot

    86
    & Rectangular box; round table
    & Grasp the box with both hands; lift it off the table
    & Lift the box from the round table using both hands. \\[2pt]

    87
    & Drink can; drawer cabinet
    & Open the drawer; pick up the can; place it inside
    & Open the top drawer and put the drink can inside. \\[2pt]

    88
    & Crate with handles
    & Bend down; grasp both handles; lift the crate
    & Pick up the crate from the floor with both hands. \\[2pt]

    89
    & Bottle; drawer cabinet; storage box; table
    & Take the bottle out of the drawer; place it in the box
    & Take the bottle out of the top drawer and put it in the box on the table. \\[2pt]

    90
    & Book; table
    & Support the book; lift the cover to open it
    & Open the book on the table. \\[2pt]

    91
    & Drink can; drawer cabinet
    & Pick up the can; place it in the top drawer
    & Move the can from the cabinet top into the top drawer. \\[2pt]

    92
    & Cargo box; table; hand truck
    & Lift the box with both hands; place it on the hand truck
    & Move the cargo box from the table onto the hand truck. \\[2pt]

    93
    & Drink can; drawer cabinet
    & Pull the drawer open; place the can inside
    & Pull out the top drawer and place the can in it. \\[2pt]

    94
    & Bottle; low table
    & Bend forward; grasp and lift the bottle
    & Pick up the bottle from the low table. \\[2pt]

    95
    & Bottle; table; drawer cabinet
    & Lift the bottle; move it into the top drawer
    & Put the bottle from the table into the cabinet's top drawer. \\[2pt]

    96
    & Box with handles; table
    & Bend down; lift the box with both hands; set it on the table
    & Pick up the box from the floor and place it on the table. \\[2pt]

    97
    & Red block; drawer cabinet
    & Grasp and lift the block; place it in the drawer
    & Put the red block from the cabinet top into the top drawer. \\[2pt]

    98
    & Vase; side table
    & Lift and support the vase; bend down; set it on the floor
    & Move the vase from the table to the floor. \\[2pt]

    99
    & Drink can; drawer cabinet
    & Open the drawer; lift the can; put it inside
    & Put the can in the top drawer after opening it. \\[2pt]

    100
    & Storage crate; shelving unit
    & Lift the crate with both hands; lower it onto the next shelf
    & Move the crate to the shelf directly below it. \\[2pt]

    101
    & Cylinder; drawer cabinet; crate; table
    & Pull the drawer open; take out the cylinder; place it in the crate
    & Take the cylinder out of the top drawer and place it in the crate on the table. \\[2pt]

    102
    & Storage box; table
    & Bend down; lift the box with both hands; place it on the table
    & Lift the box from the floor onto the table. \\[2pt]

    103
    & Drink can; drawer cabinet
    & Pull open the drawer; pick up the can; set it inside
    & Open the top drawer, then place the drink can inside. \\[2pt]

    104
    & Tall stool
    & Grasp the stool with both hands; lift and carry it
    & Pick up the stool with both hands and carry it. \\[2pt]

% AUTHOR CHECK: Task 105 (V1 Task 88) retains a provisional mapping.
% Taxonomy key: sonic_0/task23; adopted data directory: sonic_0_enhance/task33.
% The source does not establish this as a confirmed historical rename.
    105
    & Red block; drawer cabinet
    & Lift the block; place it in the top drawer; close the drawer
    & Put the block from the cabinet top into the top drawer, then close the drawer. \\[2pt]

    106
    & Storage crate; tall shelving unit
    & Bend down; lift the crate with both hands; place it on the shelf
    & Pick up the crate from the floor and place it on the second shelf from the bottom. \\[2pt]

    107
    & Drink can; drawer cabinet
    & Open the upper drawer; lift the can; place it inside
    & Pull open the top drawer and put the drink can inside. \\[2pt]

    108
    & Storage box; cabinet; small table
    & Grasp the box with both hands; lift and move it onto the table
    & Move the storage box from the cabinet top onto the table. \\[2pt]

\end{longtable}

% Long-Horizon Execution
% Keep the caption, header, and several task rows together.
\Needspace{10\baselineskip}
\begin{longtable}{@{}
    >{\centering\arraybackslash}p{0.07\LocoManTaskContentWidth}
    >{\RaggedRight\arraybackslash}p{0.26\LocoManTaskContentWidth}
    >{\RaggedRight\arraybackslash}p{0.30\LocoManTaskContentWidth}
    >{\RaggedRight\arraybackslash}p{0.37\LocoManTaskContentWidth}
    @{}}
    \caption{Detailed task specifications for \textbf{Long-Horizon Execution} (13 tasks; Task IDs~109--121).}
    \label{tab:tasks_long_horizon_execution} \\
    \toprule
    \textbf{Task ID} & \textbf{Objects} & \textbf{Actions} & \textbf{Instruction} \\
    \midrule
    \endfirsthead

    \caption[]{Detailed task specifications for \textbf{Long-Horizon Execution} (continued).} \\
    \toprule
    \textbf{Task ID} & \textbf{Objects} & \textbf{Actions} & \textbf{Instruction} \\
    \midrule
    \endhead

    \midrule
    \multicolumn{4}{@{}r@{}}{\textit{Continued on next page}} \\
    \endfoot

    \bottomrule
    \endlastfoot

    109
    & Bottle; cabinet; refrigerator
    & Pick up the bottle; open the upper door; place the bottle inside; close the door
    & Put the bottle from the cabinet into the upper refrigerator compartment and close the door. \\[2pt]

    110
    & Mug; basket; coffee table
    & Place the mug in the basket; grasp and lift the basket
    & Put the mug in the basket, then pick up the basket. \\[2pt]

    111
    & Toilet; plunger
    & Lift the toilet lid; pick up the plunger; place it in the bowl
    & Open the toilet lid and place the plunger in the toilet bowl. \\[2pt]

    112
    & Red block; cola bottle; crate; pedal bin; table
    & Press the pedal; put the block in the bin; place the bottle in the crate
    & Put the red block in the trash bin and the cola bottle in the crate. \\[2pt]

    113
    & Soap dispenser; sink cabinet
    & Pick up the dispenser; open the cabinet; bend down and place it inside
    & Put the soap dispenser in the cabinet under the sink. \\[2pt]

    114
    & Bottle; cabinet; refrigerator with drawers
    & Open the lower door; pull out the drawer; place the bottle inside; close the drawer and door
    & Put the bottle from the cabinet into the middle refrigerator drawer, then close the drawer and lower door. \\[2pt]

    115
    & Bottle; drawer cabinet; basket; table
    & Take the bottle from the drawer; put it in the basket; lift the basket onto the table
    & Take the bottle out of the top drawer, put it in the basket, and move the basket onto the table. \\[2pt]

    116
    & Tube; cabinet; sink
    & Take out the tube; close the cabinet door; place the tube in the sink
    & Take the tube out of the cabinet under the sink, close the cabinet door, and put the tube in the sink. \\[2pt]

    117
    & Green cylinder; cola bottle; crate; pedal bin; table
    & Step on the pedal; place the cylinder in the bin; put the bottle in the crate
    & Place the cylinder in the trash bin and put the cola bottle in the crate. \\[2pt]

    118
    & Wine bottle; cabinet; refrigerator
    & Lift the bottle; open the refrigerator; put the bottle inside; close the door
    & Move the wine bottle from the cabinet into the refrigerator, then close the door. \\[2pt]

    119
    & Candle; bowl; mug; dresser
    & Place the candle in the bowl; open the drawer; put the mug inside; close the drawer
    & Put the candle in the bowl, then place the mug in the upper-left drawer and close it. \\[2pt]

    120
    & Bottle; red block; basket; pedal bin; table
    & Put the bottle in the basket; press the pedal; place the block in the bin
    & Put the bottle in the basket, then step on the trash bin pedal and put the red block inside. \\[2pt]

    121
    & Refrigerator with an internal drawer
    & Open the lower door; reach inside; pull out the bottom drawer
    & Open the lower refrigerator door and pull out the bottom drawer. \\[2pt]

\end{longtable}

\LocoManFinishTables

\end{document}